\documentclass[letterpaper]{article} 
\usepackage{latexml}
\iflatexml
    \usepackage{xcolor}
\else
    \usepackage[preprint]{aaai2027}
\fi
\usepackage[hyphens]{url}  
\usepackage{graphicx} 
\usepackage{natbib}  
\usepackage{caption} 
\iflatexml
    \usepackage{pifont}
\else
    \usepackage{algorithm}
    \usepackage{algorithmic}
    \usepackage{pifont}

    \usepackage{newfloat}
    \usepackage{listings}
    \DeclareCaptionStyle{ruled}{labelfont=normalfont,labelsep=colon,strut=off}
    \floatstyle{ruled}
    \newfloat{listing}{tb}{lst}{}
    \floatname{listing}{Listing}
\fi

\usepackage{booktabs}

\iflatexml\else
\fi

\title{Bridging Representation and Optimization in Physics-Informed Neural Networks via Spectrum-Aware Feasible Manifold Learning}

\iflatexml

\author{
    Xinyi Zhang\textsuperscript{1} \and
    Yuange Liu\textsuperscript{1} \and
    Lincen Yang\textsuperscript{2} \and
    Tianrui Hui\textsuperscript{1} \and
    Yimin Liu\textsuperscript{1,*} \and
    Qi Zang\textsuperscript{1} \and
    Nan Pu\textsuperscript{1,*} \and
    Wenjing Li\textsuperscript{1} \and
    Zhun Zhong\textsuperscript{1}
}
\date{}
\setcitestyle{aysep={}}

\else

\author{
    Xinyi Zhang\textsuperscript{\rm 1},
    Yuange Liu\textsuperscript{\rm 1},
    Lincen Yang\textsuperscript{\rm 2},
    Tianrui Hui\textsuperscript{\rm 1},\\
    Yimin Liu\textsuperscript{\rm 1}\corresponding,
    Qi Zang\textsuperscript{\rm 1},
    Nan Pu\textsuperscript{\rm 1}\corresponding,
    Wenjing Li\textsuperscript{\rm 1},
    Zhun Zhong\textsuperscript{\rm 1}
}

\affiliations{
    \textsuperscript{\rm 1}Hefei University of Technology, Hefei, China\\
    \textsuperscript{\rm 2}Leiden University, Leiden, The Netherlands\\
    n.pu@outlook.com, yiminliu@mail.hfut.edu.cn
}

\fi

\usepackage{amsmath}
\usepackage{amssymb}
\usepackage{multirow}
\usepackage[hidelinks]{hyperref}

\begin{document}

\maketitle

\iflatexml
\begin{center}
\textsuperscript{1}Hefei University of Technology, Hefei, China\\
\textsuperscript{2}Leiden University, Leiden, The Netherlands\\
\textsuperscript{*}Corresponding authors:
n.pu@outlook.com, yiminliu@mail.hfut.edu.cn
\end{center}
\else
\pagestyle{plain}
\thispagestyle{plain}
\fi

\begin{abstract}
Physics-Informed Neural Networks (PINNs) have achieved remarkable progress in solving partial differential equations (PDEs). However, their performance on challenging problems such as reaction-diffusion and wave-dominated equations remains limited due to the complex multiscale oscillatory structures of their solutions. Existing approaches mainly improve spectral representation by enhancing the network's ability to capture multiscale frequency components. Nevertheless, under soft-constraint training, stronger representational capacity does not necessarily translate into higher prediction accuracy and may even degrade performance. We attribute this drawback to a representation-optimization mismatch, arising from 1) limited spectral information integration and 2) severe optimization conflicts. To address these challenges, we propose a novel plug-and-play Spectrum-Aware Feasible Manifold Learning (SFML) framework, which integrates a Backbone-Decoupled Spectral Router (BSR) with Feasible Manifold Reparameterization (FMR). BSR introduces an independent gated routing pathway that learns task-adaptive multiscale spectral signals without modifying the native solver, enabling more flexible and effective spectral information integration. FMR embeds the BSR-enhanced prediction into a learnable feasible manifold that enforces prescribed conditions by construction through reparameterization. Together, these two components enhance spectral expressivity while mitigating optimization conflicts, bridge representation and optimization, and hence consistently improve prediction accuracy. Extensive experiments on eight representative PDE benchmarks demonstrate the broad applicability of SFML across diverse equation types. On the 1D Wave benchmark, SFML reduces the rMAE of KAN from $0.0437$ to $0.0026$, achieving a $94.1\%$ error reduction.
\end{abstract}

\iflatexml
\noindent\textbf{Code} --- \url{https://github.com/ZhangXinyi227/SFML}
\else
\begin{links}
    \link{Code}{https://github.com/ZhangXinyi227/SFML}
\end{links}
\fi

\begin{figure}[!t]
    \centering
    \iflatexml
\includegraphics[width=\columnwidth]{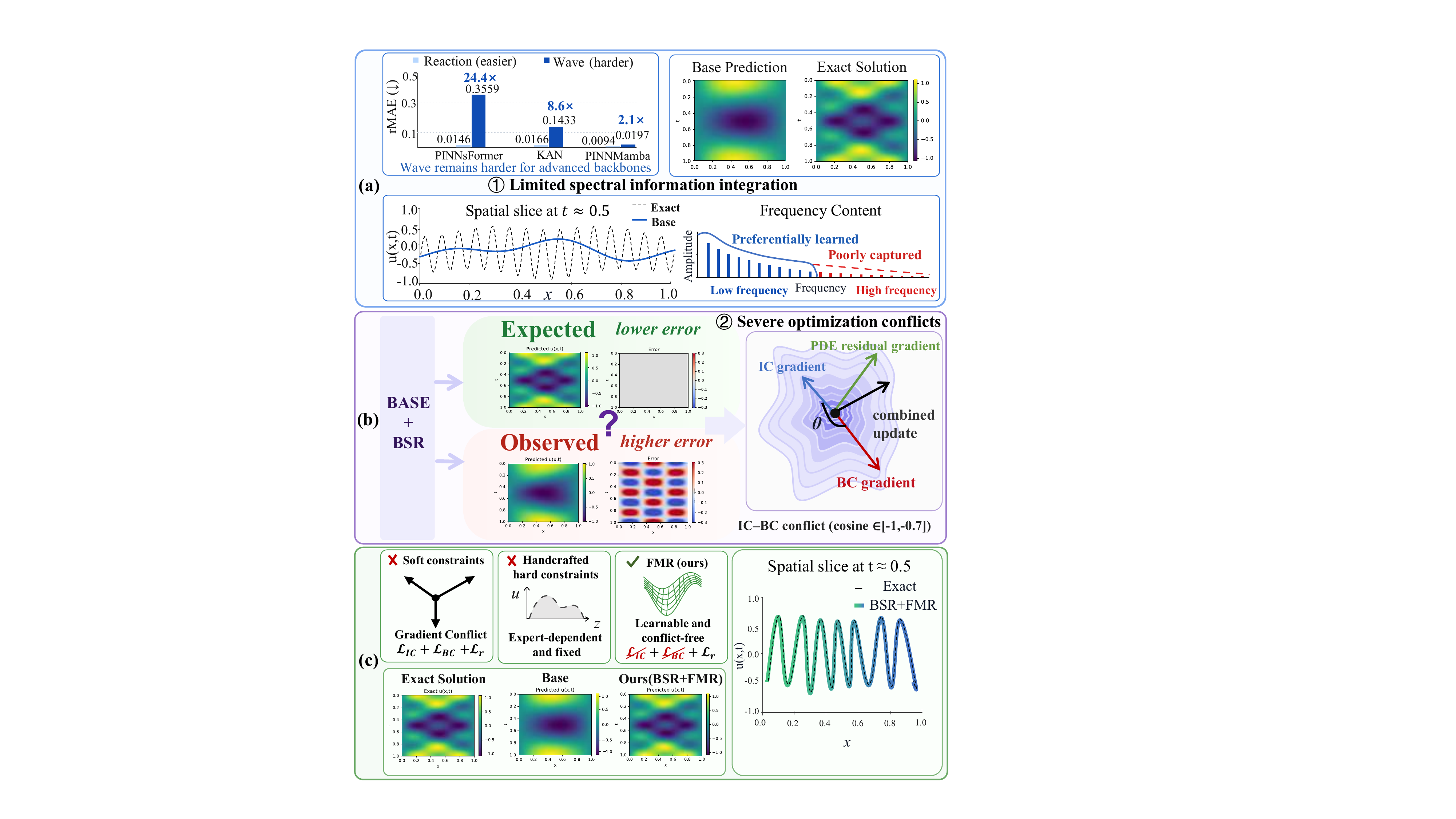}
\else
\includegraphics[width=\columnwidth]{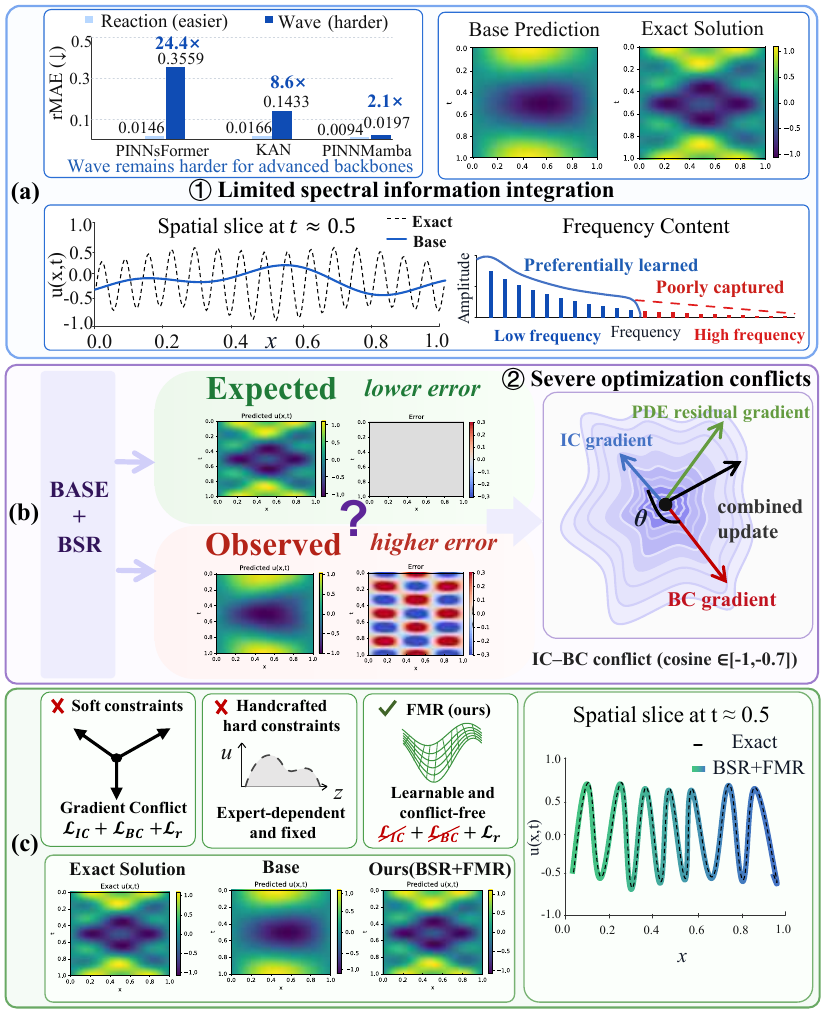}
\fi
    \caption{Motivation for SFML. (a) Wave PDEs remain challenging, and neural solvers favor low frequencies and miss oscillatory components. (b) BSR may increase prediction error, as its added spectral capacity remains subject to severe IC--BC gradient conflict and is difficult to optimize effectively. (c) FMR embeds the BSR-enhanced predictor in a learnable feasible manifold, allowing both pathways to be optimized for the governing equation without interference from condition-penalty gradients.
    }
    \label{fig:motivation}
\end{figure}

\section{Introduction}
Physics-Informed Neural Networks (PINNs) approximate PDE solutions by minimizing governing-equation residuals together with initial-condition (IC) and boundary-condition (BC) losses~\citep{raissi2019physics}. Recent advances have significantly improved their performance on a broad range of PDEs,
including Poisson, reaction-diffusion, and Navier-Stokes equations~\citep{wu2024ropinn}. 
However, wave-dominated PDEs, which are used in many practical applications, such as seismic imaging, acoustic simulation, and structural vibration analysis, remain particularly
challenging~\citep{NEURIPS2020_55053683,NEURIPS2024_cf112959}. 

Specifically, the key challenge lies in the fact that their solutions contain rich multiscale oscillatory structures: as shown in Figure~\ref{fig:motivation}(a), the three
representative solvers reported by \citet{xu2025sub} exhibit substantially higher rMAE on the wave equation than on the reaction equation under the same experimental protocol. 

Existing PINN-based methods have proposed several ways to mitigate the problem, which have progressed from Fourier features and periodic activations to multiscale architectures and specialized spectral training strategies~\citep{wang2021eigenvector,wu2025iterative}. These methods improve multiscale spectral representation, yet under standard soft-constraint training~\citep{krishnapriyan2021characterizing}, this increased capacity does not necessarily improve accuracy and may even degrade it. We attribute this behavior to a representation--optimization mismatch arising from two issues. \textbf{\ding{172} Limited spectral information integration.}
Existing methods embed spectral priors into coordinate encodings or network architectures, tying spectral enhancement to specific backbones~\citep{wang2021eigenvector} and limiting generalization across them. Moreover, the injected spectral components are not adaptively integrated with the native prediction, potentially introducing redundant information or interfering with backbone-learned representations~\citep{NEURIPS2020_55053683}. \textbf{\ding{173} Severe optimization conflicts.} Soft constraints jointly optimize the governing-equation, IC, and BC objectives, whose gradients may conflict~\citep{krishnapriyan2021characterizing}. Moreover, the additional spectral representation pathways further exacerbate these conflicts, as they are trained under competing objectives and become vulnerable to gradient imbalance, diminishing or even negating their benefits~\citep{wang2021understanding,liu2025config}. 

\par
To jointly address these issues, we propose Spectrum-Aware Feasible Manifold Learning (SFML). As illustrated in Figure~\ref{fig:motivation}(c), SFML consists of a Backbone-Decoupled Spectral Router (BSR) and Feasible Manifold Reparameterization (FMR).
As for \ding{172}, BSR constructs a multiscale spectral dictionary and learns a task-adaptive routed spectral signal, whose contribution is adaptively controlled by a learnable gate while the original neural PDE solver remains the primary prediction pathway. As for \ding{173}, we observe that handcrafted hard constraints can eliminate condition-penalty gradients by embedding the prescribed conditions directly into the solution parameterization. However, they rely on problem-specific auxiliary-function design, impose fixed feasible parameterizations, and often require redesign when the domain or prescribed conditions change~\citep{sukumar2022exact}. To overcome these limitations, we propose FMR, which projects an unconstrained neural field into a learnable homogeneous envelope, yielding a problem-adaptive feasible parameterization that enforces the prescribed conditions by construction. Together, BSR and FMR jointly enhance spectral representation while mitigating optimization conflicts, allowing the enhanced representational capacity to be more effectively translated into accurate PDE solutions.

\par
Our main contributions are summarized as follows. 

\begin{itemize}
\item We identify an essential mismatch issue in PINNs that significantly limits their ability to solve wave-dominated PDEs. Accordingly, we propose a novel SFML framework based on feasible manifold learning to address the issue following a \textbf{plug-and-play} fashion.
\item We design a backbone-decoupled BSR to dynamically route task-adaptive multiscale spectral components, thus improving spectral information integration in PINNs.

\item 
We propose FMR, which adaptively enforces prescribed conditions via learnable manifold reparameterization, eliminating condition-penalty conflicts while avoiding handcrafted, problem-specific auxiliary functions.

\item We evaluate SFML on eight PDEs, demonstrating broad accuracy gains.
Notably, SFML achieves the best rMAE of $0.0018$ on Forced Wave,
compared with $0.0396$ for the strongest backbone baseline.

\end{itemize}

\section{Related Work}
\subsection{Physics-Informed Neural Networks}
PINNs solve PDEs by incorporating governing equations together with IC and BC constraints into training \citep{raissi2019physics,NEURIPS2025_d274ea8b}. Recent work has enhanced their expressiveness through improved pointwise approximators, such as QRes \citep{bu2021quadratic} and KANs \citep{liu2025kan}, and sequence-modeling architectures, such as PINNsFormer \citep{ICLR2024_a6f27630}, PINNMamba \citep{xu2025sub}, and ML-PINN \citep{gao2025ml}. These studies primarily improve PINNs by designing more expressive or specific architectures. \textit{Complementary to these approaches, our \textbf{plug-and-play} framework can be integrated with diverse PINN backbones.}

\subsection{Spectral Bias and Frequency-Aware Learning}
PINNs favor low-frequency functions, making high-frequency components difficult to learn \citep{NEURIPS2020_55053683,NEURIPS2024_cf112959}, particularly for wave equations with persistent oscillations and multiscale frequency structures \citep{NEURIPS2025_4e52bbb9}. Existing methods mitigate spectral bias through Fourier feature mappings \citep{NEURIPS2020_55053683,wang2021eigenvector,liu2025diminishing}, periodic activations \citep{NEURIPS2020_53c04118}, multiscale and multi-grade architectures \citep{liu2020multi,NEURIPS2024_cf112959}, Fourier-enhanced representations \citep{wu2025iterative,kaminsky2026overcoming,cooley2024fourier}, and neuro-spectral physics-informed architectures \citep{NEURIPS2025_4e52bbb9}. Unlike these inflexible methods~\citep{NEURIPS2025_4e52bbb9,kaminsky2026overcoming} that hard-wire spectral priors into the representation, architecture, or training procedure, \textit{we propose a flexible and backbone-decoupled spectral router to adaptively integrate task-specific spectral information.}

\subsection{Constraint Enforcement in PINN Learning}
PINNs typically impose physical constraints/conditions through weighted penalties, coupling the governing-equation residual with multiple objectives \citep{raissi2019physics,wang2021understanding}. This formulation can cause loss imbalance and conflicting gradients among the governing-equation, IC, and BC objectives \citep{wang2021understanding,liu2025config}. Adaptive weighting and gradient coordination can alleviate these difficulties, but they retain the coupled optimization and do not guarantee exact feasibility \citep{wang2021understanding,liu2025config}. Hard-constraint methods instead enforce feasibility by construction using polynomial neural forms, distance functions, or trigonometric and exponential auxiliary functions \citep{lagaris1998artificial,lagari2020systematic,sukumar2022exact,chen2025pinn}. However, these methods rely on handcrafted auxiliary functions that prescribe fixed feasible parameterizations, whose design and selection are problem dependent and may require manual redesign when the domain or prescribed conditions change. \textit{In contrast, FMR removes the condition-penalty terms and gradients of soft-constraint training and replaces handcrafted auxiliary functions with a learnable, problem-adaptive parameterization that remains exactly feasible.}

\section{Preliminary}
\subsection{Problem Formulation for Wave-Dominated PDEs}
\label{sec:problem}

Consider the $m$-th spatiotemporal PDE task defined over
$\mathcal{D}^{(m)}=\Omega^{(m)}\times[0,T^{(m)}]$:
\begin{equation}
\begin{aligned}
\mathcal{F}^{(m)}[u](\mathbf{z}) &= 0,
&& \mathbf{z}\in\mathcal{D}^{(m)},\\
\mathcal{C}^{(m)}[u](\mathbf{z}) &= c^{(m)}(\mathbf{z}),
&& \mathbf{z}\in\Gamma^{(m)},
\end{aligned}
\label{eq:problem}
\end{equation}
where $\mathbf{z}=[\mathbf{x},t]$,
$u:\mathcal{D}^{(m)}\rightarrow\mathbb{R}^{d_u}$ is the
physical field, and $\mathcal{F}^{(m)}$ is the governing
differential operator. Let $J_m$ denote the number of prescribed
conditions and $\Gamma_j^{(m)}$ the set on which the $j$-th condition
is imposed. Then
$\Gamma^{(m)}=\bigcup_{j=1}^{J_m}\Gamma_j^{(m)}$, while
$\mathcal{C}^{(m)}$ and $c^{(m)}$ stack the corresponding function-value
or derivative trace operators and target traces, respectively.

We focus on wave-dominated PDEs, whose solutions contain
persistent propagating, oscillatory, or multiscale structures.
These components are essential to the governing dynamics, while
the prescribed initial and boundary traces jointly determine their
subsequent propagation.

Let
$v:\mathcal{D}^{(m)}\rightarrow\mathbb{R}^{d_u}$
denote an arbitrary candidate prediction. Given a finite residual
collocation set $\mathcal{X}_r\subset\mathcal{D}^{(m)}$ and condition
collocation sets
$\mathcal{X}_{c,j}\subset\Gamma_j^{(m)}$, we define the empirical
governing-equation and prescribed-condition loss functionals as
\begin{equation}
\mathcal{L}_r[v]
=
\frac{1}{|\mathcal{X}_r|}
\sum_{\mathbf{z}_i\in\mathcal{X}_r}
\left\|
\mathcal{F}^{(m)}[v](\mathbf{z}_i)
\right\|_2^2,
\label{eq:residual_loss}
\end{equation}
and
\begin{equation}
\mathcal{L}_{c,j}[v]
=
\frac{1}{|\mathcal{X}_{c,j}|}
\sum_{\mathbf{z}_i\in\mathcal{X}_{c,j}}
\left\|
\mathcal{C}_{j}^{(m)}[v](\mathbf{z}_i)
-
c_{j}^{(m)}(\mathbf{z}_i)
\right\|_2^2,
\label{eq:condition_loss}
\end{equation}
where $\mathcal{C}_{j}^{(m)}$ and $c_{j}^{(m)}$ denote the
$j$-th components of the stacked condition operator
$\mathcal{C}^{(m)}$ and target trace $c^{(m)}$, respectively.
Standard soft-constraint training minimizes
\begin{equation}
\mathcal{L}_{\mathrm{soft}}[v]
=
\lambda_r\mathcal{L}_r[v]
+
\sum_{j=1}^{J_m}
\lambda_{c,j}\mathcal{L}_{c,j}[v]
+
\lambda_{\mathrm{aux}}\mathcal{L}_{\mathrm{aux}}[v].
\label{eq:soft_objective}
\end{equation}
For the original backbone predictor, this objective is evaluated as
$\mathcal{L}_{\mathrm{soft}}
[u_{\theta}^{\mathrm{base}}]$,
where $\mathcal{L}_r$ penalizes the governing-equation residual,
$\mathcal{L}_{c,j}$ enforces the $j$-th prescribed condition,
and $\mathcal{L}_{\mathrm{aux}}$ denotes an optional
backbone-specific objective~\citep{xu2025sub}. 

\subsection{Gradient Compatibility under Soft Constraints}
\label{sec:gradient_compatibility}

Under soft-constraint optimization~\citep{krishnapriyan2021characterizing}, the governing-equation residual, IC and BC losses, and the optional auxiliary term in Eq.~\eqref{eq:soft_objective} are optimized simultaneously. Since these objectives generally correspond to
different physical constraints, their optimization directions may not be consistent, leading to gradient interference during training.

To quantify the interaction between different objectives, let
$\mathbf{g}_i=\nabla_{\Theta}\mathcal{L}_i$ denote the gradient of the
$i$-th objective with respect to the trainable parameters $\Theta$.
We measure the pairwise gradient alignment using the cosine similarity

\begin{equation}
    \rho_{i,j}
    =
    \frac{
        \left\langle
        \mathbf{g}_i,\mathbf{g}_j
        \right\rangle
    }{
        \|\mathbf{g}_i\|_2
        \|\mathbf{g}_j\|_2
        +
        \epsilon
    },
\label{eq:gradient_similarity}
\end{equation}
in which $\epsilon>0$ is a small constant for numerical stability. 
A positive $\rho_{i,j}$ indicates that the two objectives promote
consistent parameter updates, whereas $\rho_{i,j}<0$ indicates
conflicting optimization directions. Smaller values of
$\rho_{i,j}$ correspond to more severe gradient interference, with
$\rho_{i,j}=-1$ representing complete directional opposition.

\section{Methodology}

\begin{figure}[t]
    \centering
    \iflatexml
\includegraphics[width=\columnwidth]{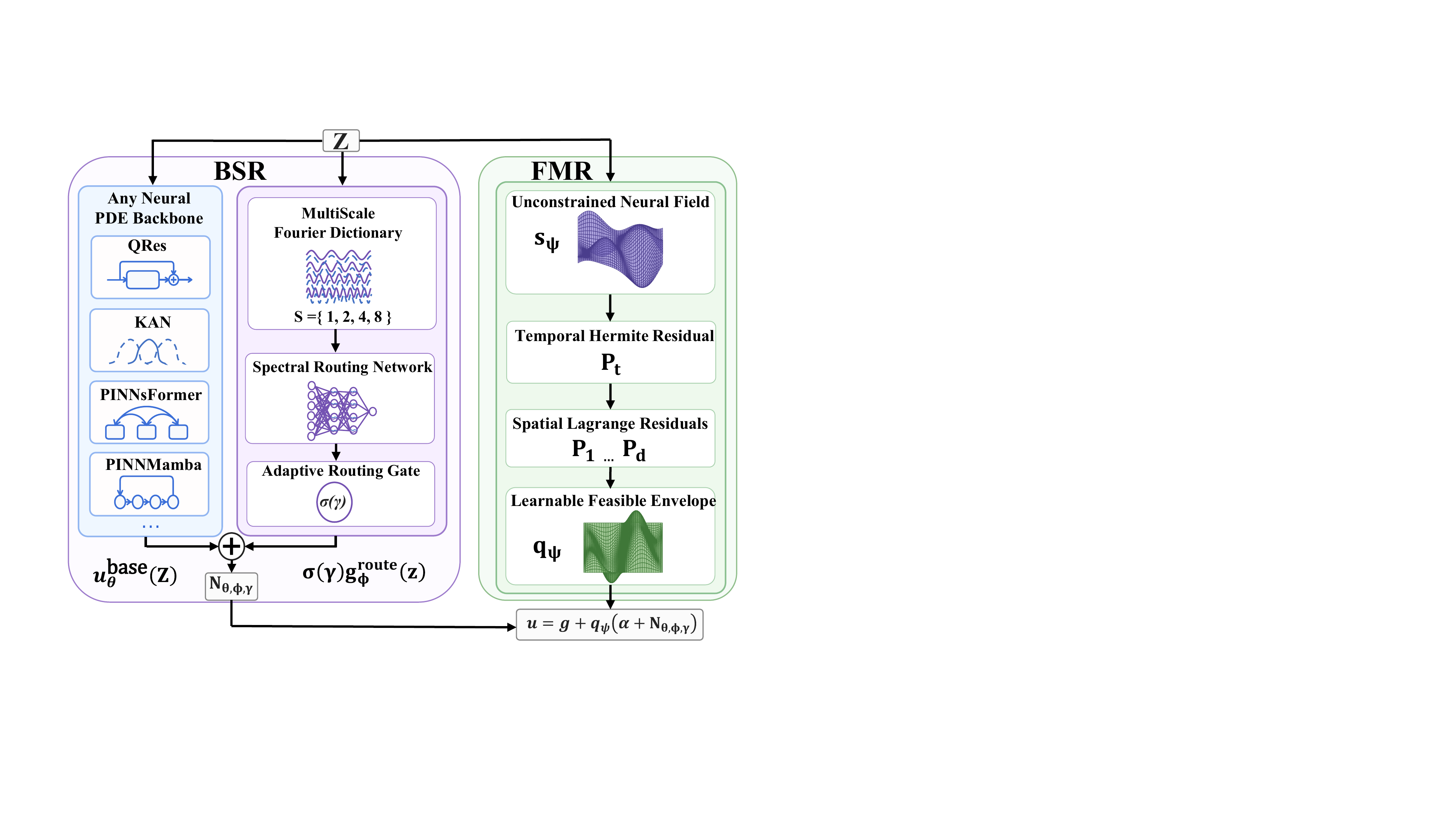}
\else
\includegraphics[width=\columnwidth]{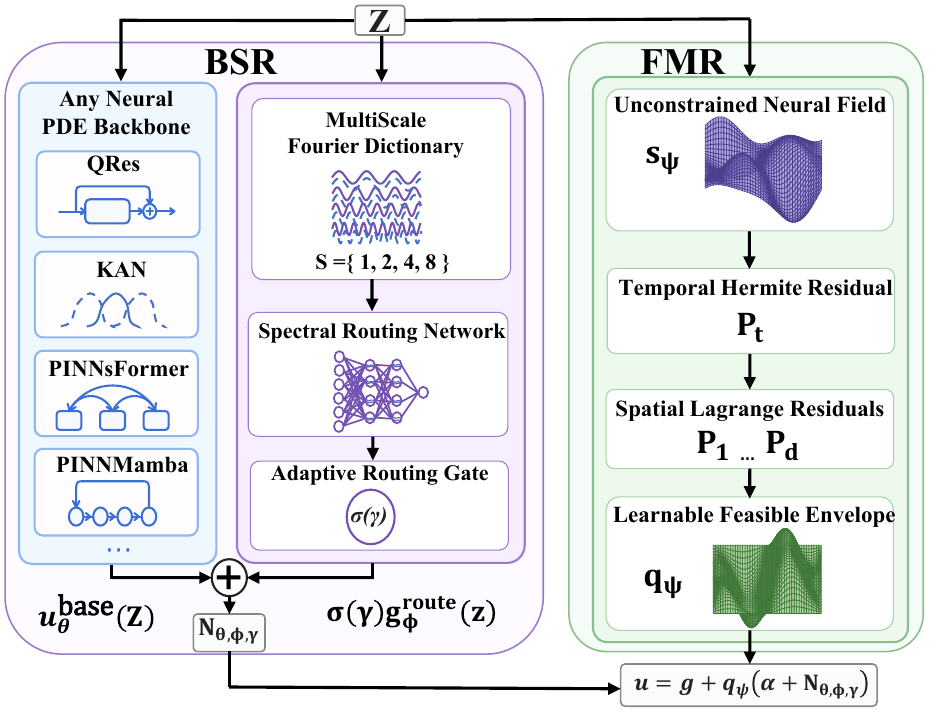}
\fi
    \caption{Overview of SFML. The input coordinate $\mathbf{z}$ is fed to both BSR and FMR. BSR adds a gated multiscale routed spectral signal to the backbone output, yielding $N_{\theta,\phi,\gamma} =u_{\theta}^{\mathrm{base}} +\sigma(\gamma)g_{\phi}^{\mathrm{route}}$. Meanwhile, FMR applies task-dependent interpolation-residual operators to an unconstrained neural field to construct a learnable feasible envelope $q_{\psi}$. The final prediction $u=g+q_{\psi}(\alpha+N_{\theta,\phi,\gamma})$ combines the BSR-enhanced output with the feasible envelope and satisfies the prescribed conditions by construction.}
    \label{fig:framework}
\end{figure}

To mitigate the rigid integration of spectral priors and their
vulnerability to soft-constraint optimization conflicts, we propose SFML, a plug-and-play framework illustrated in
Figure~\ref{fig:framework}. SFML consists of two complementary
components: BSR introduces controllable, backbone-decoupled spectral routing, while FMR embeds the enhanced prediction into a learnable
feasible solution family that satisfies the prescribed conditions by
construction.

\subsection{Backbone-Decoupled Spectral Router}
\label{sec:BSR}

Neural PDE solvers typically exhibit a spectral bias toward low-frequency
and smooth components
\citep{NEURIPS2020_55053683,ICLR2024_a6f27630}.
Existing frequency-aware approaches mainly enhance spectral representation
through coordinate encodings or redesign solver architectures, which
couple spectral adaptation with specific backbone structures.
In contrast, we introduce BSR,
which establishes an independent spectral routing pathway without
modifying the underlying solver architecture.
BSR preserves the original solver as the primary prediction pathway and
adaptively routes complementary multiscale spectral components through a
lightweight auxiliary network.
This design expands the accessible frequency space while maintaining the
backbone-specific inductive bias.

\noindent\textbf{Multiscale Spectral Dictionary.}
To provide diverse frequency candidates independently of the backbone,
BSR constructs a fixed multiscale random Fourier dictionary.
Let
$\mathbf{z}=[\mathbf{x},t]\in\mathbb{R}^{d_z}$
denote the spatiotemporal coordinate and
$\mathcal{S}=\{s_1,\ldots,s_L\}$
a predefined set of spectral scales.
For each scale $s_{\ell}$, we construct a Fourier projection as
$
    \mathbf{B}_{\ell}
    =
    2\pi s_{\ell}\widetilde{\mathbf{B}}_{\ell},
    [\widetilde{\mathbf{B}}_{\ell}]_{ij}
    \sim\mathcal{N}(0,1),
    \label{eq:BSR_projection}
$
where
$\mathbf{B}_{\ell},
\widetilde{\mathbf{B}}_{\ell}
\in\mathbb{R}^{d_z\times K}$.
The projection matrices are sampled once and fixed during optimization.
The resulting multiscale spectral representation is
$
    \boldsymbol{\varphi}(\mathbf{z})
    =
    \operatorname*{Concat}_{\ell=1}^{L}
    \left[
        \sin\left(\mathbf{B}_{\ell}^{\top}\mathbf{z}\right),
        \cos\left(\mathbf{B}_{\ell}^{\top}\mathbf{z}\right)
    \right]
    \in\mathbb{R}^{2KL}.
    \label{eq:multiscale_fourier_features}
$ These fixed features provide a backbone-independent spectral
dictionary for routing.

\noindent\textbf{Adaptive Gated Spectral Routing.} A lightweight nonlinear router maps these frequency candidates to a
task-dependent routed spectral signal:
\begin{equation}
    g_{\phi}^{\mathrm{route}}(\mathbf{z})
    =
    \mathcal{R}_{\phi}
    \left(
        \boldsymbol{\varphi}(\mathbf{z})
    \right),
    \label{eq:spectral_routing_network}
\end{equation}
where $\mathcal{R}_{\phi}$ is implemented as a two-hidden-layer network
with trainable periodic activations.
Thus, the fixed multiscale dictionary determines the candidate
frequency space, whereas the nonlinear router learns a task-dependent
composition of these features.
Given the prediction of an arbitrary neural PDE solver
$u_{\theta}^{\mathrm{base}}(\mathbf{z})$,
BSR integrates the routed spectral signal through a learnable bounded
gate:

\begin{equation}
    N_{\theta,\phi,\gamma}(\mathbf{z})
    =
    u_{\theta}^{\mathrm{base}}(\mathbf{z})
    +
    \sigma(\gamma)
    g_{\phi}^{\mathrm{route}}(\mathbf{z}),
    \label{eq:BSR_decomposition}
\end{equation} where
$N_{\theta,\phi,\gamma}$
denotes the unconstrained prediction supplied to FMR,
$g_{\phi}^{\mathrm{route}}$
denotes the routed spectral signal,
and
$\sigma(\gamma)\in(0,1)$
controls the routing intensity.

The gate parameter $\gamma$ is initialized negatively such that the model
starts close to the original backbone prediction and progressively
activates spectral routing during optimization.
Since BSR interacts with the backbone only through output-level
composition, it remains independent of the internal solver architecture
and can augment both pointwise and sequence-based neural PDE solvers.

\subsection{Feasible Manifold Reparameterization}
\label{sec:fmr}

Although BSR enriches spectral representation, optimizing it with the governing-equation, IC, and BC objectives under soft constraints can lead to conflicting gradients, and hence may prevent the enhanced spectral capacity from being effectively utilized. 

To address this issue, we further propose FMR, which reparameterizes the enhanced prediction into a learnable feasible solution family that satisfies the prescribed conditions, thereby removing the condition-penalty gradients from optimization.

\noindent\textbf{Motivation.} For the $m$-th PDE task, we first characterize the feasible solution family induced by the prescribed conditions:

\begin{equation}
\mathcal{M}^{(m)}
=
\left\{
u \in \mathcal{H}
\;\middle|\;
\mathcal{C}^{(m)}[u]
=
c^{(m)}
\right\},
\label{eq:fmr_task_feasible_set}
\end{equation}
where $\mathcal{H}$ denotes the underlying function space. Let
$g^{(m)} \in \mathcal{M}^{(m)}$ be a lifting function satisfying the
prescribed conditions. A feasible neural parameterization can then be
constructed by adding to $g^{(m)}$ a correction whose corresponding
prescribed traces are homogeneous.

Conventional hard-constraint methods typically instantiate this
correction as
\begin{equation}
u_{\theta,\phi,\gamma}^{(m)}
=
g^{(m)}
+
B^{(m)}N_{\theta,\phi,\gamma},
\label{eq:fmr_conventional_hard_constraint}
\end{equation}
where $B^{(m)}$ is a handcrafted vanishing function. Although this
construction guarantees feasibility, $B^{(m)}$ also fixes the geometry
of the admissible correction. Its design therefore requires
task-specific expertise and may impose an overly restrictive or
task-mismatched inductive bias. \textit{In contrast, FMR replaces the fixed vanishing function with a learnable
constraint-compatible envelope whose interior geometry is optimized
through the governing-equation objective.}

\noindent\textbf{Constraint-Compatible Projection.}
For the linear trace constraints considered here,
$\mathcal{C}^{(m)}$ denotes the stacked trace operator associated with
the prescribed function-value and derivative conditions of the $m$-th
task. Given a differentiable trace-extension operator
$\mathcal{E}^{(m)}$ satisfying $\mathcal{C}^{(m)}\mathcal{E}^{(m)}
=\mathcal{I}$, we define the task-dependent projection
\begin{equation}
\mathcal{P}_{\mathcal{C}^{(m)}}
=
\mathcal{I}
-
\mathcal{E}^{(m)}\mathcal{C}^{(m)},
\label{eq:fmr_general_projection}
\end{equation}
where $\mathcal{I}$ denotes the identity operator on the corresponding
space. This construction follows classical trace-extension and
blending-function interpolation principles
\citep{gagliardo1957caratterizzazioni,gordon1971blending,
gordon1973transfinite}, and directly yields
\begin{equation}
\mathcal{C}^{(m)}
\mathcal{P}_{\mathcal{C}^{(m)}}
=
0.
\label{eq:fmr_zero_trace_property}
\end{equation}
Applying it to an unconstrained neural field $s_{\psi}^{(m)}$
therefore gives a learnable constraint-compatible envelope
\begin{equation}
q_{\psi}^{(m)}
=
\mathcal{P}_{\mathcal{C}^{(m)}}
\left[
s_{\psi}^{(m)}
\right],
\label{eq:fmr_projected_envelope}
\end{equation}
which satisfies the required homogeneous traces for arbitrary $\psi$
while its interior geometry remains learnable.

The envelope is intended to modulate a neural prediction
multiplicatively, so its traces must be preserved under multiplication
by an arbitrary smooth function. For a derivative condition of order
$\boldsymbol{\beta}$ on a manifold $\Gamma$, we compose the
interpolation-residual operators such that
$D^{\boldsymbol{\eta}}q_{\psi}^{(m)}\big|_{\Gamma}=0$ for all
$\boldsymbol{\eta}\leq\boldsymbol{\beta}$. The multivariate Leibniz
rule then gives, for any sufficiently smooth $v$,
\begin{equation}
D^{\boldsymbol{\beta}}
\left[
q_{\psi}^{(m)}v
\right]
\big|_{\Gamma}
=
\sum_{\boldsymbol{\eta}\leq\boldsymbol{\beta}}
\binom{\boldsymbol{\beta}}{\boldsymbol{\eta}}
D^{\boldsymbol{\eta}}q_{\psi}^{(m)}
\big|_{\Gamma}
D^{\boldsymbol{\beta}-\boldsymbol{\eta}}v
\big|_{\Gamma}
=
0.
\label{eq:fmr_modulated_zero_trace}
\end{equation}
Hence the learnable envelope can modulate an arbitrary neural
prediction without violating the prescribed conditions.
The extension operator can be instantiated using Lagrange, Hermite, or
transfinite interpolation according to the prescribed trace
configuration; for the wave benchmarks, we use temporal Hermite
interpolation for the initial displacement and velocity and spatial
Lagrange interpolation for the Dirichlet boundaries. The explicit operators, their composition, and the complete proof
are provided in Appendix~\ref{app:fmr_details}.

\noindent\textbf{Affine Feasible Modulation.}
Given the learnable envelope $q_{\psi}^{(m)}$, a direct way to
incorporate the backbone prediction is the purely multiplicative
parameterization
\begin{equation}
u_{\theta,\phi,\gamma,\psi}^{(m)}
=
g^{(m)}
+
q_{\psi}^{(m)}N_{\theta,\phi,\gamma}.
\label{eq:pure_multiplicative_parameterization}
\end{equation}
Taking $v=N_{\theta,\phi,\gamma}$ in
Eq.~\eqref{eq:fmr_modulated_zero_trace} confirms that this form is
feasible. However, Eq.~\eqref{eq:pure_multiplicative_parameterization}
introduces mutual scaling between the two learnable branches:
\begin{equation}
\begin{aligned}
\nabla_{\psi}u_{\theta,\phi,\gamma,\psi}^{(m)}
&=
N_{\theta,\phi,\gamma}
\nabla_{\psi}q_{\psi}^{(m)},\\
\nabla_{(\theta,\phi,\gamma)}
u_{\theta,\phi,\gamma,\psi}^{(m)}
&=
q_{\psi}^{(m)}
\nabla_{(\theta,\phi,\gamma)}
N_{\theta,\phi,\gamma}.
\end{aligned}
\label{eq:multiplicative_gradient_scaling}
\end{equation}
Consequently, a small output from either branch may weaken the update
of the other.
Motivated by reference-plus-residual parameterizations
\citep{10.1007/978-3-319-46493-0_38}, we introduce a fixed reference
coefficient $\alpha$ and define the complete FMR parameterization as
\begin{equation}
u_{\theta,\phi,\gamma,\psi}^{(m)}
=
g^{(m)}
+
q_{\psi}^{(m)}
\left(
\alpha
+
N_{\theta,\phi,\gamma}
\right).
\label{eq:fmr_solution_parameterization}
\end{equation}
Since $\alpha$ is constant, taking $v=\alpha+N_{\theta,\phi,\gamma}$
in Eq.~\eqref{eq:fmr_modulated_zero_trace} preserves all required
homogeneous traces; together with
$\mathcal{C}^{(m)}[g^{(m)}]=c^{(m)}$, the prediction belongs to
$\mathcal{M}^{(m)}$ for arbitrary $\theta$, $\phi$, $\gamma$, and
$\psi$. The corresponding condition losses therefore vanish
identically and are removed from the optimization objective. 

Its envelope gradient is
\begin{equation}
\begin{aligned}
\nabla_{\psi}u_{\theta,\phi,\gamma,\psi}^{(m)}
&=
\left(
\alpha+N_{\theta,\phi,\gamma}
\right)
\nabla_{\psi}q_{\psi}^{(m)}
\\
&=
\alpha\nabla_{\psi}q_{\psi}^{(m)}
+
N_{\theta,\phi,\gamma}
\nabla_{\psi}q_{\psi}^{(m)}.
\end{aligned}
\label{eq:affine_envelope_gradient}
\end{equation}
Hence the envelope branch retains the direct update component
$\alpha\nabla_{\psi}q_{\psi}^{(m)}$, which is independent of the
instantaneous BSR-enhanced prediction.

\subsection{Our Derived Optimization Objective}
\label{sec:framework}

Combining BSR in Eq.~\eqref{eq:BSR_decomposition}
and FMR in Eq.~\eqref{eq:fmr_solution_parameterization},
we substitute the complete SFML predictor into the empirical
residual loss in Eq.~\eqref{eq:residual_loss}:
\begin{equation}
\mathcal{L}_{r}
=
\frac{1}{|\mathcal{X}_r|}
\sum_{\mathbf{z}_i\in\mathcal{X}_r}
\left\|
\mathcal{F}^{(m)}
\left[
u_{\theta,\phi,\gamma,\psi}^{(m)}
\right](\mathbf{z}_i)
\right\|_2^2.
\label{eq:SFML_residual_loss}
\end{equation}

Because the complete SFML predictor satisfies the prescribed
conditions by construction, its corresponding condition losses vanish
identically, and the associated penalty terms are removed.
The final training objective is
\begin{equation}
\mathcal{L}_{\mathrm{SFML}}
=
\lambda_r\mathcal{L}_r
+
\lambda_{\mathrm{aux}}\mathcal{L}_{\mathrm{aux}},
\label{eq:SFML_objective}
\end{equation}
where the auxiliary term is included only when required by the
backbone. For PINNMamba~\citep{xu2025sub}, it corresponds to the
sub-sequence alignment loss evaluated using the complete SFML
prediction.

\section{Experiments}
\begin{table*}[t]
\centering

{
\small
\begin{tabular*}{\textwidth}{
@{\extracolsep{\fill}}
llcccccc
@{}
}
\toprule
& &
\multicolumn{2}{c}{1D Wave} &
\multicolumn{2}{c}{Forced Wave} &
\multicolumn{2}{c}{2D Wave} \\
\cmidrule(lr){3-4}
\cmidrule(lr){5-6}
\cmidrule(lr){7-8}
Backbone & Variant
& rMAE & rRMSE
& rMAE & rRMSE
& rMAE & rRMSE \\
\midrule

\multirow{2}{*}{QRes}
& Base
& 0.4569 & 0.4492
& 0.9001 & 0.9055
& 1.0114 & 1.0056 \\
& Base + BSR + FMR
& 0.2656 & 0.2970
& 0.0183 & 0.0214
& 1.8750 & 1.8460 \\

\multirow{2}{*}{PINNsFormer}
& Base
& 0.4553 & 0.4482
& 0.4515 & 0.4513
& 0.4488 & 0.4454 \\
& Base + BSR + FMR
& 0.3936 & 0.4127
& 0.2735 & 0.2886
& 0.1282 & 0.1389 \\

\multirow{2}{*}{PINNMamba}
& Base
& 0.0220 & 0.0221
& 0.0396 & 0.0421
& 0.0111 & 0.0107 \\
& Base + BSR + FMR
& 0.0108 & 0.0123
& 0.0096 & 0.0108
& \textbf{0.0056} & \textbf{0.0061} \\

\multirow{2}{*}{KAN}
& Base
& 0.0437 & 0.0428
& 0.4510 & 0.4513
& 0.4457 & 0.4442 \\
& Base + BSR + FMR
& \textbf{0.0026} & \textbf{0.0028}
& \textbf{0.0018} & \textbf{0.0020}
& 0.0275 & 0.0360 \\

\bottomrule
\end{tabular*}
}

\caption{Overall comparison of four neural PDE backbones with and without SFML on three wave-dominated benchmarks.}
\label{tab:overall_results}
\end{table*}

\begin{figure*}[t]
    \centering
    \iflatexml
\includegraphics[
        width=0.98\textwidth
    ]{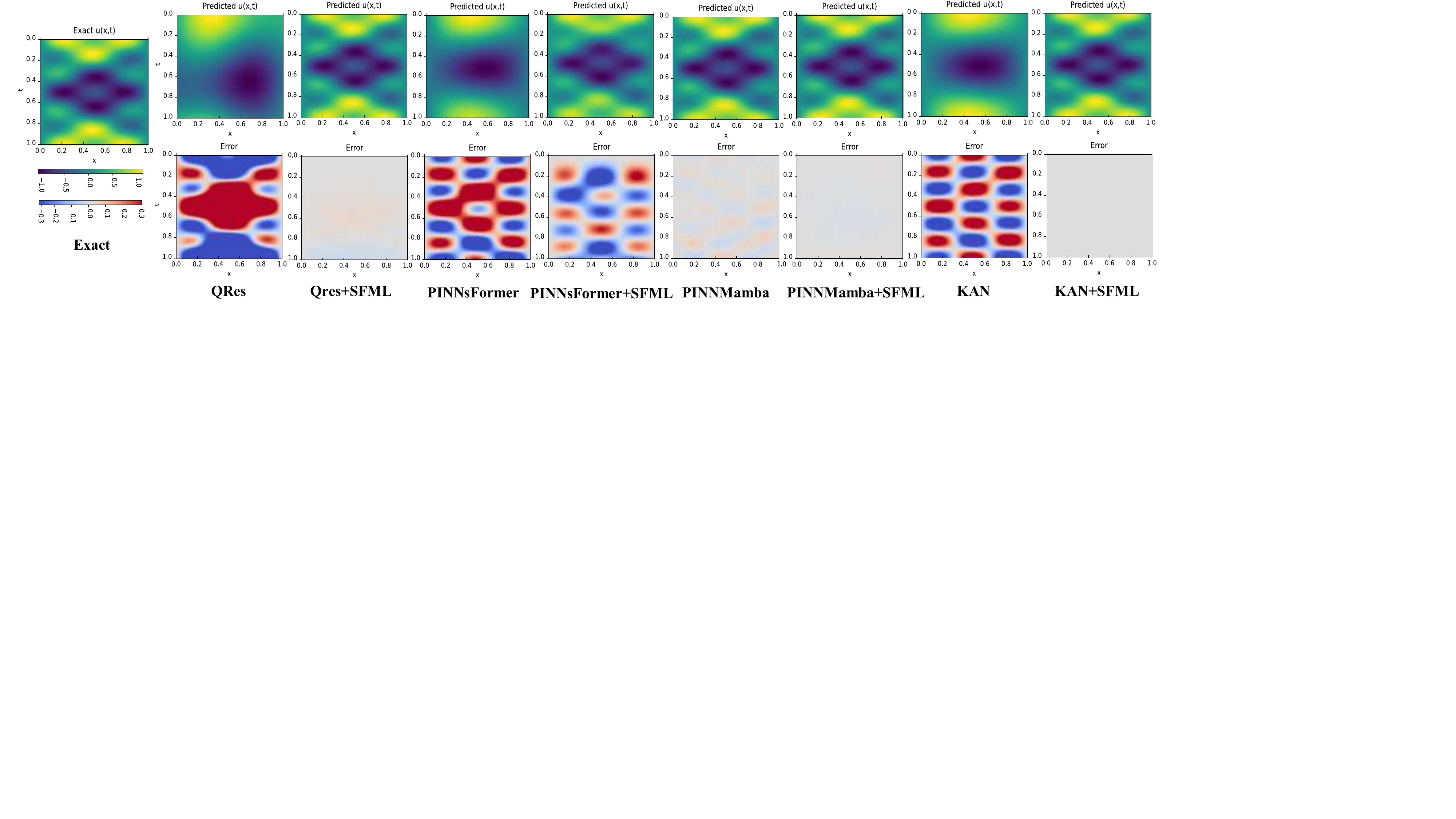}
\else
\includegraphics[
        width=0.98\textwidth
    ]{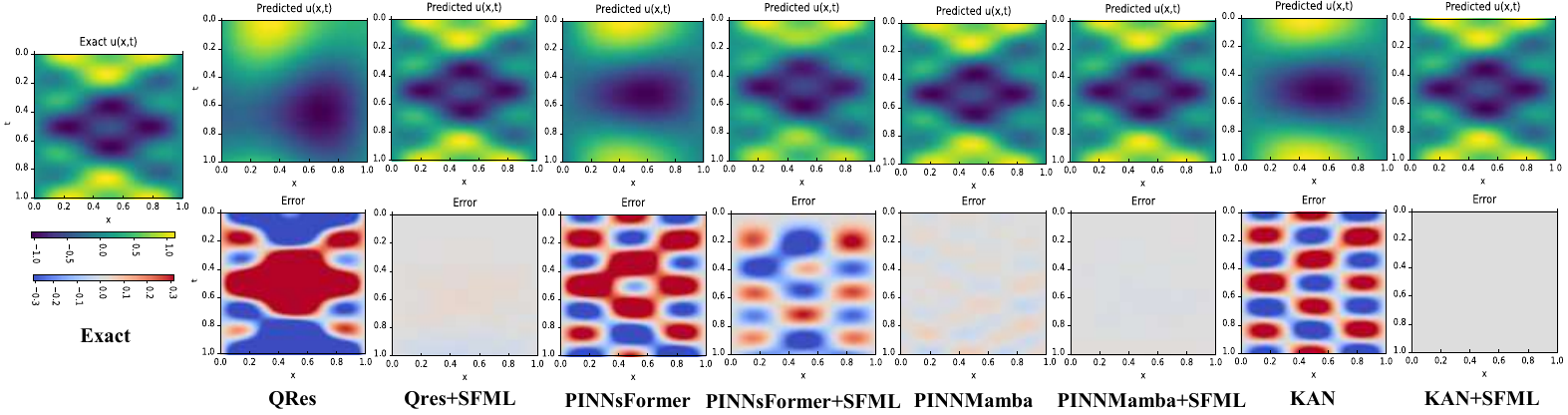}
\fi
    \caption{
Qualitative comparison on Forced Wave, showing that SFML better
recovers the oscillatory solution structure and reduces pointwise
errors across all four backbones.
}
\label{fig:forced_wave_qualitative}
\end{figure*}

\begin{table*}[t]
\centering

{
\small
\setlength{\tabcolsep}{2.6pt}

\begin{tabular*}{\textwidth}{
@{\extracolsep{\fill}}
lllccccccccc
@{}
}
\toprule
\multirow{2}{*}{ID}
&
\multirow{2}{*}{Constraint}
&
\multirow{2}{*}{Spectral module}
&
\multicolumn{2}{c}{QRes}
&
\multicolumn{2}{c}{PINNsFormer}
&
\multicolumn{2}{c}{KAN}
&
\multicolumn{2}{c}{PINNMamba}
&
\multirow{2}{*}{\shortstack{Avg.\\rMAE}}
\\
\cmidrule(lr){4-5}
\cmidrule(lr){6-7}
\cmidrule(lr){8-9}
\cmidrule(lr){10-11}
&
&
&
rMAE & rRMSE
&
rMAE & rRMSE
&
rMAE & rRMSE
&
rMAE & rRMSE
&
\\
\midrule

A
& Soft
& None
& 0.9001 & 0.9055
& 0.4515 & 0.4513
& 0.4510 & 0.4513
& 0.0396 & 0.0421
& 0.4606
\\

B
& Soft
& IFeF-RFF
& 1.0030 & 1.0011
& 0.4583 & 0.4583
& 0.4523 & 0.4523
& 0.0401 & 0.0412
& 0.4884
\\

\midrule

C
& FMR
& IFeF-RFF
& 0.2532 & 0.2870
& 0.4200 & 0.4561
& 0.0067 & 0.0076
& 0.0112 & 0.0126
& 0.1728
\\

D
& FMR
& IFeF-RFF + Gate (Ours)
& 0.2213 & 0.2450
& 0.3304 & 0.3546
& 0.0035 & 0.0037
& 0.0126 & 0.0139
& 0.1420
\\

E
& FMR
& BSR (Ours)
& \textbf{0.0183} & \textbf{0.0214}
& \textbf{0.2735} & \textbf{0.2886}
& \textbf{0.0018} & \textbf{0.0020}
& \textbf{0.0096} & \textbf{0.0108}
& \textbf{0.0758}
\\

\bottomrule
\end{tabular*}
}

\caption{
Spectral-module comparison on Forced Wave.
The upper block evaluates IFeF-RFF under soft constraints,
whereas the lower block compares IFeF-RFF, IFeF-RFF augmented with
our learnable gate, and BSR under the same FMR parameterization.
The final column reports the average rMAE across four backbones.
}
\label{tab:BSR_comparison}
\end{table*}

\begin{table*}[!t]
\centering

{
\small
\begin{tabular*}{\textwidth}{
@{\extracolsep{\fill}}
llcccccc
@{}
}
\toprule
& &
\multicolumn{2}{c}{1D Wave} &
\multicolumn{2}{c}{Forced Wave} &
\multicolumn{2}{c}{2D Wave} \\
\cmidrule(lr){3-4}
\cmidrule(lr){5-6}
\cmidrule(lr){7-8}
Backbone & Variant
& rMAE & rRMSE
& rMAE & rRMSE
& rMAE & rRMSE \\
\specialrule{0.3pt}{0pt}{0pt}

\multirow{4}{*}{QRes}
& Base
& 0.4569 & 0.4492
& 0.9001 & 0.9055
& 1.0114 & 1.0056 \\
& Base + BSR
& 1.0060 & 1.0026
& 0.3337 & 0.3351
& 0.9877 & 0.9876 \\
& Base + FMR
& 0.3411 & 0.3654
& 0.1972 & 0.2278
& 0.0144 & 0.0148 \\
& Base + BSR + FMR
& 0.2656 & 0.2970
& 0.0183 & 0.0214
& 1.8750 & 1.8460 \\
\specialrule{0.3pt}{0pt}{0pt}

\multirow{4}{*}{PINNsFormer}
& Base
& 0.4553 & 0.4482
& 0.4515 & 0.4513
& 0.4488 & 0.4454 \\
& Base + BSR
& 0.5252 & 0.5166
& 0.5560 & 0.5600
& 0.1475 & 0.1500 \\
& Base + FMR
& 0.3913 & 0.4074
& 0.2914 & 0.3178
& 0.1490 & 0.1673 \\
& Base + BSR + FMR
& 0.3936 & 0.4127
& 0.2735 & 0.2886
& 0.1282 & 0.1389 \\
\specialrule{0.3pt}{0pt}{0pt}

\multirow{4}{*}{PINNMamba}
& Base
& 0.0220 & 0.0221
& 0.0396 & 0.0421
& 0.0111 & 0.0107 \\
& Base + BSR
& 0.0231 & 0.0236
& 0.0419 & 0.0443
& 0.8363 & 0.8703 \\
& Base + FMR
& 0.0204 & 0.0209
& 0.0174 & 0.0182
& 0.0093 & 0.0100 \\
& Base + BSR + FMR
& 0.0108 & 0.0123
& 0.0096 & 0.0108
& 0.0056 & 0.0061 \\
\specialrule{0.3pt}{0pt}{0pt}

\multirow{4}{*}{KAN}
& Base
& 0.0437 & 0.0428
& 0.4510 & 0.4513
& 0.4457 & 0.4442 \\
& Base + BSR
& 0.0171 & 0.0169
& 0.4341 & 0.4352
& 0.5719 & 0.5922 \\
& Base + FMR
& 0.0082 & 0.0088
& 0.0066 & 0.0072
& 0.0338 & 0.0501 \\
& Base + BSR + FMR
& 0.0026 & 0.0028
& 0.0018 & 0.0020
& 0.0275 & 0.0360 \\

\bottomrule
\end{tabular*}
}

\caption{Component-wise and combined effects of BSR and FMR across three wave benchmarks.}
\label{tab:component_ablation}
\end{table*}

\begin{table}[t]
\centering

{
\small
\setlength{\tabcolsep}{3.8pt}
\begin{tabular}{lcccc}
\toprule
\multirow{2}{*}{Formulation}
&
\multicolumn{2}{c}{KAN}
&
\multicolumn{2}{c}{PINNMamba}
\\
\cmidrule(lr){2-3}
\cmidrule(lr){4-5}
&
rMAE & rRMSE
&
rMAE & rRMSE
\\
\midrule

Soft
& 0.4510 & 0.4513
& 0.0396 & 0.0421
\\

Trigonometric
& 0.2842 & 0.3185
& 0.0204 & 0.0229
\\

Polynomial
& 0.5231 & 0.5624
& 0.0206 & 0.0222
\\

Exponential
& 0.3550 & 0.3829
& 0.0437 & 0.0489
\\

FMR (Ours)
& \textbf{0.0066} & \textbf{0.0072}
& \textbf{0.0174} & \textbf{0.0182}
\\

\bottomrule
\end{tabular}
}

\caption{
Constraint formulation comparison on Forced Wave with KAN and
PINNMamba.
}
\label{tab:constraint_comparison}
\end{table}

\subsection{Experimental Setup and Training Details}
\label{sec:experimental_setup}

We instantiate SFML on four PINN backbones: QRes~\citep{bu2021quadratic} and KAN~\citep{liu2025kan} as pointwise backbones, and PINNsFormer~\citep{ICLR2024_a6f27630} and PINNMamba~\citep{xu2025sub} as sequence backbones. All four backbones are evaluated on the three core wave benchmarks: 1D Wave, Forced Wave, and 2D Wave, covering multiscale wave propagation, externally forced oscillatory dynamics, and higher-dimensional spatial propagation. To assess broader applicability beyond the core wave setting, we additionally evaluate SFML with KAN on five PDEs: Forced Fisher--KPP, Heat, Korteweg--de Vries, diffusion--sorption, and advection--diffusion; the corresponding results are reported in Appendix~\ref{app:additional_pde_results}. We train all models for 1,000 L-BFGS iterations~\citep{liu1989limited} and evaluate their performance using relative mean absolute error (rMAE) and relative root mean square error (rRMSE). Further experimental setup and training details are provided in
Appendix~\ref{app:experimental_details}.

\subsection{Main Results}
\label{sec:overall_results}
We present the rMAE and rRMSE on 1D Wave, Forced Wave, and 2D Wave in Table~\ref{tab:overall_results}. SFML broadly outperforms the original backbones and achieves the best performance on all three benchmarks. For the challenging Forced Wave problem shown in Figure~\ref{fig:forced_wave_qualitative}, SFML effectively recovers the oscillatory solution structure and mitigates backbone-specific prediction distortions, achieving substantially lower errors across all four backbones. SFML further improves KAN on all five additional PDEs
reported in Appendix~\ref{app:additional_pde_results}. \textit{Overall, SFML delivers broad accuracy gains across eight PDEs.}

\subsection{Ablation Study}
\label{sec:ablation_study}
\noindent\textbf{BSR.}
For a controlled comparison, we retain the RFF-based latent-space
enrichment of IFeF-PINN~\citep{wu2025iterative} but replace its
original iterative two-stage optimization with a common single-stage
protocol using the same optimizer and training budget. Rows A and B
of Table~\ref{tab:BSR_comparison} show that IFeF-RFF under soft
constraints increases the average rMAE from $0.4606$ to $0.4884$,
confirming that spectral enrichment alone is not reliably exploited.
With FMR fixed, learnable gating reduces the average rMAE from
$0.1728$ to $0.1420$ (Rows C and D), while replacing the latent RFF
branch with BSR further lowers it to $0.0758$ (Row E). These results
validate both learnable spectral control and the backbone-decoupled multiscale routing design of BSR.

\noindent\textbf{FMR.} To determine whether the gains of FMR in Table~\ref{tab:component_ablation} arise solely from exact
constraint enforcement, we compare it with soft training and three
handcrafted hard-constraint envelopes. The polynomial envelope follows
classical neural-form constructions
\citep{lagaris1998artificial,lagari2020systematic}, while the
trigonometric and exponential envelopes follow the auxiliary-function
families studied in AT-PINN-HC~\citep{chen2025pinn}.
Each envelope is instantiated to satisfy the same prescribed initial and boundary conditions. All variants use identical collocation
points, optimizers, and training budgets. Table~\ref{tab:constraint_comparison} shows that the performance of
handcrafted hard constraints depends strongly on the selected envelope. In contrast, FMR preserves the prescribed traces while learning the interior geometry of the feasible correction instead of fixing it analytically. This allows FMR to avoid manual envelope selection and adapt the feasible representation to the governing equation and backbone, thereby achieving the lowest rMAE on both backbones.

\subsection{In-Depth Analysis}

\begin{figure}[!t]
    \centering
    \iflatexml
\includegraphics[width=\linewidth]
    {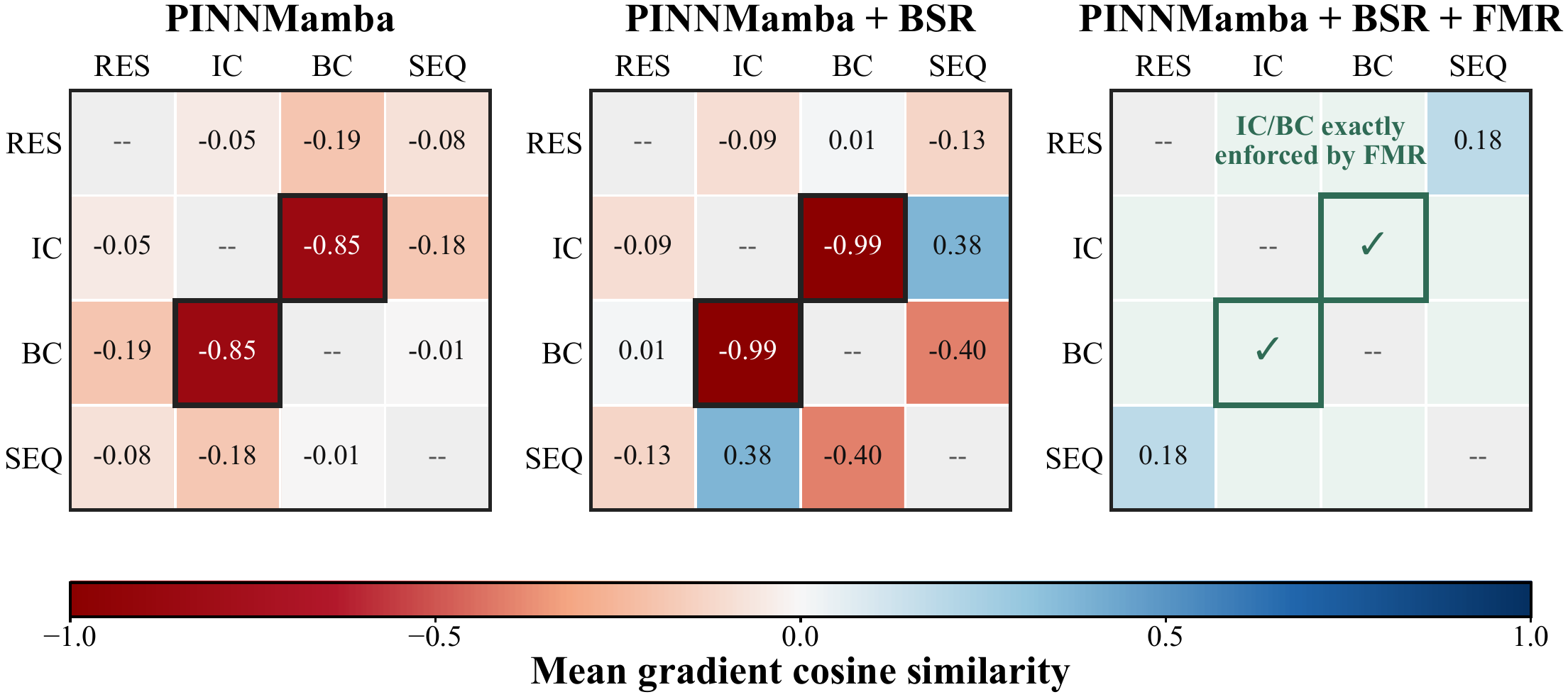}
\else
\includegraphics[width=\linewidth]
    {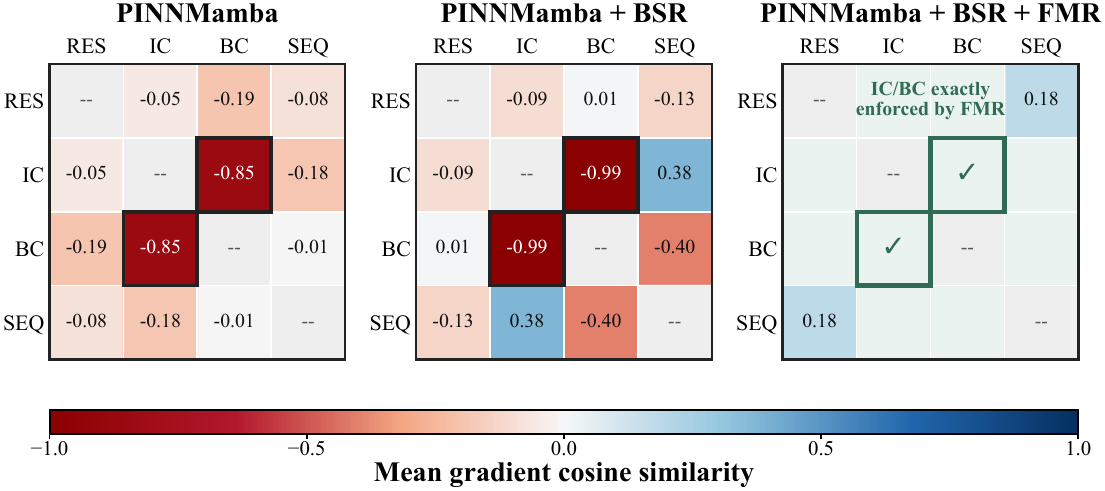}
\fi
\caption{
Mean pairwise gradient cosine similarities for PINNMamba on 1D Wave.
BSR strengthens the IC--BC conflict, whereas FMR removes the
corresponding penalty gradients by enforcing both conditions exactly.
}
\label{fig:gradient_conflict}
\end{figure}

\noindent\textbf{Why Frequency Enhancement Alone Is Insufficient.}
\label{sec:BSR_analysis}
Table~\ref{tab:component_ablation} shows that BSR improves only 5 of
the 12 backbone--task pairs under soft constraints and can severely
degrade accuracy. Figure~\ref{fig:gradient_conflict}
provides an optimization-level explanation, showing that BSR
strengthens the IC--BC gradient conflict from $-0.85$ to $-0.99$ and
produces nearly opposite descent directions for two conditions that
must be satisfied simultaneously. Across all BSR-enhanced cases, the IC--BC cosine similarities are
consistently negative, ranging from $-1.0000$ to $-0.7315$, with full
results provided in Appendix~\ref{app:gradient_conflict}. Thus, expanding spectral capacity
without removing the coupled condition penalties does not reliably
translate into lower prediction error.

\noindent\textbf{Feasible Manifold Reparameterization Unlocks Frequency Enhancement.}
\label{sec:feasible_unlocks} Once FMR enforces the prescribed conditions by construction and
removes the corresponding penalty terms, BSR+FMR generally
outperforms FMR alone, the base model, and the BSR-only variant. The reversal on PINNMamba for 2D Wave is particularly
striking: BSR alone increases rMAE from $0.0111$ to $0.8363$, whereas
BSR+FMR reduces it to $0.0056$. Thus, FMR does not merely provide an accuracy gain; it makes the added spectral capacity reliably exploitable.

\begin{table}[t]
\centering

{
\small
\setlength{\tabcolsep}{4pt}

\begin{tabular}{@{}lcc@{}}
\toprule
Parameterization & rMAE & rRMSE \\
\midrule

$u=g+q_{\psi}N_{\theta,\phi,\gamma}$
& 0.0310 & 0.0365 \\

$u=g+\alpha q_{\psi}$
& 0.0346 & 0.0386 \\

$u=g+q_{\psi}(\alpha+N_{\theta,\phi,\gamma})$
& \textbf{0.0108} & \textbf{0.0123} \\

\bottomrule
\end{tabular}
}

\caption{Affine feasible parameterization ablation on 1D Wave using PINNMamba ($\alpha=0.5$).}
\label{tab:feasible_parameterization_control}
\end{table}

\noindent\textbf{Affine Parameterization Ablation.} Table~\ref{tab:feasible_parameterization_control} isolates the two
terms of the affine feasible parameterization on 1D Wave using
PINNMamba. The complete formulation substantially outperforms both
the purely multiplicative and envelope-only variants, supporting the
complementary roles of the backbone-independent feasible correction
and backbone-conditioned modulation.

\section{Conclusion}

In this paper, we reveal a representation-optimization mismatch that limits spectral enhancement in PINNs. To address this mismatch, we propose SFML, a plug-and-play framework combining backbone-decoupled spectral routing with feasible manifold reparameterization. SFML effectively bridges spectral representation and constraint-aware optimization, achieving broad accuracy gains across eight PDEs.

\section*{Acknowledgments}
This work was funded by the National Natural Science Foundation of China (No. 62602176). The computation is completed on the HPC Platform of Hefei University of Technology.

\bibliography{references}

\clearpage
\appendix
\setcounter{secnumdepth}{2}

\section*{Appendix Contents}

\begin{itemize}
  \item \textbf{\hyperref[app:benchmarks]{A. Eight-PDE Benchmark Suite and Additional Results}}
    \begin{itemize}
      \item \hyperref[app:core_wave_benchmarks]{A.1 Three Core Wave Benchmarks}
      \item \hyperref[app:additional_pde_benchmarks]{A.2 Five Additional PDE Benchmarks}
      \item \hyperref[app:additional_pde_results]{A.3 Results on the Five Additional PDE Benchmarks}
    \end{itemize}

  \item \textbf{\hyperref[app:backbones]{B. Backbone Architectures}}
    \begin{itemize}
      \item \hyperref[app:backbone_qres]{B.1 QRes}
      \item \hyperref[app:backbone_pinnsformer]{B.2 PINNsFormer}
      \item \hyperref[app:backbone_pinnmamba]{B.3 PINNMamba}
      \item \hyperref[app:backbone_kan]{B.4 KAN}
    \end{itemize}

  \item \textbf{\hyperref[app:experimental_details]{C. Experimental Protocol and Implementation Details}}
    \begin{itemize}
      \item \hyperref[app:training_evaluation_setup]{C.1 Training and Evaluation Setup}
      \item \hyperref[app:module_configurations]{C.2 Model and Module Configurations}
      \item \hyperref[app:parameter_sensitivity]{C.3 Parameter Sensitivity Analysis}
    \end{itemize}

  \item \textbf{\hyperref[app:fmr_details]{D. Detailed Construction and Analysis of FMR}}
    \begin{itemize}
      \item \hyperref[app:fmr_operators]{D.1 Explicit Interpolation-Residual Operators}
      \item \hyperref[app:fmr_composition]{D.2 Composition of Constraint-Compatible Operators}
      \item \hyperref[app:fmr_task_specific]{D.3 Task-Specific FMR Instantiations}
      \item \hyperref[app:fmr_complete_proof]{D.4 Complete Feasibility Proof}
    \end{itemize}

  \item \textbf{\hyperref[app:gradient_conflict]{E. Full IC--BC Gradient Conflict Results}}

  \item \textbf{\hyperref[app:hard_constraint_baselines]{F. Handcrafted Hard-Constraint Baselines}}

  \item \textbf{\hyperref[app:computational_cost]{G. Computational Cost}}
    \begin{itemize}
      \item \hyperref[app:computational_cost_1d]{G.1 Computational Cost on 1D Wave}
      \item \hyperref[app:computational_cost_2d]{G.2 Computational Cost on 2D Wave}
    \end{itemize}

  \item \textbf{\hyperref[app:additional_comparisons]{H. Additional Comparisons and Analysis}}
    \begin{itemize}
      \item \hyperref[app:qres_compatibility]{H.1 Backbone Compatibility of QRes on 2D Wave}
      \item \hyperref[app:full_method_comparisons]{H.2 Full-Method Comparisons}
      \item \hyperref[app:adaptive_spectral_comparisons]{H.3 Comparisons with Adaptive Spectral Methods}
      \item \hyperref[app:tfc_comparison]{H.4 Comparison with Theory of Functional Connections}
    \end{itemize}

  \item \textbf{\hyperref[app:extended_constraints]{I. Extended Constraint Settings and Optimization Stability}}
    \begin{itemize}
      \item \hyperref[app:neumann_constraints]{I.1 Bilateral Neumann Boundary Conditions}
      \item \hyperref[app:nonlinear_boundary]{I.2 Nonlinear Boundary Conditions}
      \item \hyperref[app:moving_boundary]{I.3 Moving-Boundary Domains}
      \item \hyperref[app:nonlocal_constraints]{I.4 Nonlocal Constraints}
      \item \hyperref[app:fmr_optimization_stability]{I.5 Optimization Stability of FMR}
      \item \hyperref[app:conditional_hard_constraints]{I.6 Comparison with Conditional Hard Constraints}
    \end{itemize}

  \item \textbf{\hyperref[app:extended_pde_benchmarks]{J. Extended PDE Benchmarks}}
    \begin{itemize}
      \item \hyperref[app:high_frequency_long_time]{J.1 Higher Wavenumbers and Longer Time Horizons}
      \item \hyperref[app:klein_gordon]{J.2 Nonlinear Klein--Gordon Equation}
      \item \hyperref[app:nonunit_domain]{J.3 Non-Unit Aspect-Ratio Domains}
    \end{itemize}

  \item \textbf{\hyperref[app:grid_density]{K. Grid Density and Evaluation Stability}}
    \begin{itemize}
      \item \hyperref[app:training_grid_sensitivity]{K.1 Training-Grid Sensitivity}
      \item \hyperref[app:evaluation_grid_stability]{K.2 Evaluation-Grid Stability}
    \end{itemize}
\end{itemize}
\section{Eight-PDE Benchmark Suite and Additional Results}
\label{app:benchmarks}

\subsection{Three Core Wave Benchmarks}
\label{app:core_wave_benchmarks}

The core benchmark suite contains three wave equations with
multifrequency initial states, external forcing, or
higher-dimensional propagation. All temporal domains are $t\in[0,1]$.

\subsubsection{One-Dimensional Wave Equation}
\label{app:benchmark_1d_wave}

The one-dimensional wave equation is defined on
$(x,t)\in[0,1]\times[0,1]$ by
\begin{equation}
    u_{tt}(x,t)-4u_{xx}(x,t)=0.
\label{eq:app_1d_wave}
\end{equation}
The prescribed initial conditions are
\begin{equation}
\begin{aligned}
    u(x,0)
    &=
    \sin(\pi x)
    +
    \frac{1}{2}\sin(3\pi x),\\
    u_t(x,0)
    &=0,
\end{aligned}
\label{eq:app_1d_wave_ic}
\end{equation}
with homogeneous Dirichlet boundary conditions
\begin{equation}
    u(0,t)=u(1,t)=0.
\label{eq:app_1d_wave_bc}
\end{equation}
The analytical solution is
\begin{equation}
\begin{aligned}
    u(x,t)
    &=
    \sin(\pi x)\cos(2\pi t)\\
    &\quad+
    \frac{1}{2}
    \sin(3\pi x)\cos(6\pi t).
\end{aligned}
\label{eq:app_1d_wave_solution}
\end{equation}
The two spatial eigenmodes induce distinct temporal frequencies.

\subsubsection{Forced Wave Equation}
\label{app:benchmark_forced_wave}

The forced wave equation is defined on
$(x,t)\in[0,1]\times[0,1]$ by
\begin{equation}
    u_{tt}(x,t)
    -
    4u_{xx}(x,t)
    =
    16A\pi^{2}\sin(2\pi x),
    \qquad
    A=0.1.
\label{eq:app_forced_wave}
\end{equation}
It uses the same initial conditions as the one-dimensional wave
benchmark:
\begin{equation}
\begin{aligned}
    u(x,0)
    &=
    \sin(\pi x)
    +
    \frac{1}{2}\sin(3\pi x),\\
    u_t(x,0)
    &=0,
\end{aligned}
\label{eq:app_forced_wave_ic}
\end{equation}
together with
\begin{equation}
    u(0,t)=u(1,t)=0.
\label{eq:app_forced_wave_bc}
\end{equation}
The analytical solution is
\begin{equation}
\begin{aligned}
    u(x,t)
    &=
    \sin(\pi x)\cos(2\pi t)
    +
    \frac{1}{2}
    \sin(3\pi x)\cos(6\pi t)\\
    &\quad+
    A\sin(2\pi x)
    \left[
        1-\cos(4\pi t)
    \right].
\end{aligned}
\label{eq:app_forced_wave_solution}
\end{equation}
The final term is the response generated by the stationary external
forcing.

\subsubsection{Two-Dimensional Wave Equation}
\label{app:benchmark_2d_wave}

The two-dimensional wave equation is defined on
$(x,y,t)\in[0,1]^2\times[0,1]$ by
\begin{equation}
    u_{tt}(x,y,t)
    -
    u_{xx}(x,y,t)
    -
    u_{yy}(x,y,t)
    =
    0.
\label{eq:app_2d_wave}
\end{equation}
The initial displacement and velocity are
\begin{equation}
\begin{aligned}
    u(x,y,0)
    &=
    \left[
        \sin(\pi x)
        +
        \frac{1}{2}\sin(3\pi x)
    \right]
    \sin(\pi y),\\
    u_t(x,y,0)
    &=0.
\end{aligned}
\label{eq:app_2d_wave_ic}
\end{equation}
Homogeneous Dirichlet conditions are imposed on all spatial
boundaries:
\begin{equation}
\begin{aligned}
    u(0,y,t)
    &=
    u(1,y,t)
    =
    0,\\
    u(x,0,t)
    &=
    u(x,1,t)
    =
    0.
\end{aligned}
\label{eq:app_2d_wave_bc}
\end{equation}
The analytical solution is
\begin{equation}
\begin{aligned}
    u(x,y,t)
    &=
    \sin(\pi x)\sin(\pi y)
    \cos\left(\sqrt{2}\pi t\right)\\
    &\quad+
    \frac{1}{2}
    \sin(3\pi x)\sin(\pi y)
    \cos\left(\sqrt{10}\pi t\right).
\end{aligned}
\label{eq:app_2d_wave_solution}
\end{equation}
This benchmark combines multiple spatial eigenmodes with
two-dimensional propagation.

\subsection{Five Additional PDE Benchmarks}
\label{app:additional_pde_benchmarks}

We further evaluate SFML on five additional PDEs spanning nonlinear
reaction--diffusion, linear diffusion, nonlinear sorption,
advection--diffusion, and dispersive dynamics.
All temporal domains are $t\in[0,1]$.
\subsubsection{Forced Fisher--KPP Equation}
\label{app:benchmark_fisher_kpp}

The forced Fisher--KPP equation is defined on
$(x,t)\in[0,1]\times[0,1]$ by
\begin{equation}
    u_t(x,t)
    -
    D u_{xx}(x,t)
    -
    r u(x,t)\bigl[1-u(x,t)\bigr]
    =
    f_{\mathrm{FKPP}}(x,t),
\label{eq:app_fisher_kpp}
\end{equation}
where
\begin{equation}
    D=10^{-2},
    \qquad
    r=1.
\label{eq:app_fisher_kpp_parameters}
\end{equation}
We use the manufactured multifrequency solution
\begin{equation}
\begin{aligned}
    u_{\mathrm{FKPP}}^{\star}(x,t)
    =
    0.2e^{-t}\sin^{2}(\pi x)
    +
    0.1te^{-t}\sin^{2}(4\pi x).
\end{aligned}
\label{eq:app_fisher_kpp_solution}
\end{equation}
The source term is determined by
\begin{equation}
\begin{aligned}
    f_{\mathrm{FKPP}}
    =
    \partial_t u_{\mathrm{FKPP}}^{\star}
    -
    D\,\partial_{xx}u_{\mathrm{FKPP}}^{\star}
    -
    r u_{\mathrm{FKPP}}^{\star}
    \left(
        1-u_{\mathrm{FKPP}}^{\star}
    \right).
\end{aligned}
\label{eq:app_fisher_kpp_source}
\end{equation}
The corresponding initial and boundary conditions are
\begin{equation}
\begin{aligned}
    u(x,0)
    &=
    0.2\sin^{2}(\pi x),\\
    u(0,t)
    &=
    u(1,t)
    =
    0.
\end{aligned}
\label{eq:app_fisher_kpp_conditions}
\end{equation}

\subsubsection{Heat Equation}
\label{app:benchmark_heat}

The heat equation is defined on
$(x,t)\in[0,1]\times[0,1]$ by
\begin{equation}
    u_t(x,t)
    -
    0.25u_{xx}(x,t)
    =
    0.
\label{eq:app_heat}
\end{equation}
The initial and boundary conditions are
\begin{equation}
\begin{aligned}
    u(x,0)
    &=
    \sin(\pi x),\\
    u(0,t)
    &=
    u(1,t)
    =
    0.
\end{aligned}
\label{eq:app_heat_conditions}
\end{equation}
The analytical solution is
\begin{equation}
    u(x,t)
    =
    \exp\left(-0.25\pi^2t\right)
    \sin(\pi x).
\label{eq:app_heat_solution}
\end{equation}

\subsubsection{Korteweg--de Vries Equation}
\label{app:benchmark_kdv}

The Korteweg--de Vries equation is defined on
$(x,t)\in[-1,1]\times[0,1]$ by
\begin{equation}
    u_t(x,t)
    +
    u(x,t)u_x(x,t)
    +
    0.0025u_{xxx}(x,t)
    =
    0.
\label{eq:app_kdv}
\end{equation}
The prescribed initial condition is
\begin{equation}
u(x,0)=\cos(\pi x),
\label{eq:app_kdv_ic}
\end{equation}
with the endpoint condition
\begin{equation}
u(-1,t)=u(1,t).
\label{eq:app_kdv_bc}
\end{equation}
Prediction errors are evaluated against the numerical reference
solution stored in the accompanying KdV dataset.

\subsubsection{Diffusion--Sorption Equation}
\label{app:benchmark_diffusion_sorption}

The diffusion--sorption equation is defined on
$(x,t)\in[0,1]\times[0,1]$ by
\begin{equation}
    u_t(x,t)
    -
    \frac{\tau D}{R(u(x,t))}
    u_{xx}(x,t)
    =
    f_{\mathrm{ds}}(x,t),
\label{eq:app_diffusion_sorption}
\end{equation}
where
\begin{equation}
    R(u)
    =
    1+
    \frac{1-\varphi}{\varphi}
    \rho_b K_f n_f
    u^{n_f-1}.
\label{eq:app_retardation_factor}
\end{equation}
The physical parameters are
\begin{equation}
\begin{aligned}
    \tau &= 500,
    &
    D &= 5\times10^{-4},\\
    \varphi &= 0.29,
    &
    \rho_b &= 2880,\\
    K_f &= 3.5\times10^{-4},
    &
    n_f &= 0.874.
\end{aligned}
\label{eq:app_diffusion_sorption_parameters}
\end{equation}
We use the manufactured solution
\begin{equation}
\begin{aligned}
    u^{\star}_{\mathrm{ds}}(x,t)
    =
    0.6
    &+
    0.1e^{-t}\sin(\pi x)\\
    &+
    0.15te^{-t}\sin(8\pi x),
\end{aligned}
\label{eq:app_diffusion_sorption_solution}
\end{equation}
which determines
\begin{equation}
    f_{\mathrm{ds}}
    =
    \partial_tu^{\star}_{\mathrm{ds}}
    -
    \frac{\tau D}
    {R(u^{\star}_{\mathrm{ds}})}
    \partial_{xx}u^{\star}_{\mathrm{ds}}.
\label{eq:app_diffusion_sorption_source}
\end{equation}
The corresponding initial and boundary conditions are
\begin{equation}
\begin{aligned}
    u(x,0)
    &=
    0.6+0.1\sin(\pi x),\\
    u(0,t)
    &=
    u(1,t)
    =
    0.6.
\end{aligned}
\label{eq:app_diffusion_sorption_conditions}
\end{equation}

\subsubsection{Advection--Diffusion Equation}
\label{app:benchmark_advection_diffusion}

The advection--diffusion equation is defined on
$(x,t)\in[0,1]\times[0,1]$ by
\begin{equation}
    u_t(x,t)
    +
    cu_x(x,t)
    -
    \nu u_{xx}(x,t)
    =
    f_{\mathrm{ad}}(x,t),
\label{eq:app_advection_diffusion}
\end{equation}
with
\begin{equation}
    c=1,
    \qquad
    \nu=10^{-2}.
\label{eq:app_advection_diffusion_parameters}
\end{equation}
The manufactured solution is
\begin{equation}
\begin{aligned}
    u^{\star}_{\mathrm{ad}}(x,t)
    =
    0.1e^{-t}\sin(\pi x)
    +
    0.15te^{-t}\sin(8\pi x),
\end{aligned}
\label{eq:app_advection_diffusion_solution}
\end{equation}
and the source term is defined by
\begin{equation}
    f_{\mathrm{ad}}
    =
    \partial_tu^{\star}_{\mathrm{ad}}
    +
    c\,\partial_xu^{\star}_{\mathrm{ad}}
    -
    \nu\,\partial_{xx}u^{\star}_{\mathrm{ad}}.
\label{eq:app_advection_diffusion_source}
\end{equation}
The associated initial and boundary conditions are
\begin{equation}
\begin{aligned}
    u(x,0)
    &=
    0.1\sin(\pi x),\\
    u(0,t)
    &=
    u(1,t)
    =
    0.
\end{aligned}
\label{eq:app_advection_diffusion_conditions}
\end{equation}

\subsection{Results on the Five Additional PDE Benchmarks}
\label{app:additional_pde_results}

We evaluate SFML beyond the three core wave benchmarks on
Forced Fisher--KPP, Heat, KdV, diffusion--sorption, and
advection--diffusion. All
experiments use KAN as the backbone and follow the common training
protocol described in Section~\ref{app:experimental_details}.
Table~\ref{tab:app_additional_pde_results} reports the resulting
rMAE and rRMSE.

\begin{table}[t]
\centering
\small
\begin{tabular*}{\columnwidth}{
@{\extracolsep{\fill}}
llcc
@{}
}
\toprule
Benchmark
& Method
& rMAE
& rRMSE \\
\midrule
Forced Fisher--KPP
& KAN
& 0.001549
& 0.001834 \\
& KAN+SFML
& \textbf{0.000284}
& \textbf{0.000309} \\
\addlinespace

Heat
& KAN
& 0.000196
& 0.000201 \\
& KAN+SFML
& \textbf{0.000092}
& \textbf{0.000086} \\
\addlinespace

KdV
& KAN
& 0.576044
& 0.698937 \\
& KAN+SFML
& \textbf{0.346573}
& \textbf{0.473451} \\
\addlinespace

Diffusion--sorption
& KAN
& 0.000366
& 0.000464 \\
& KAN+SFML
& \textbf{0.000057}
& \textbf{0.000078} \\
\addlinespace

Advection--diffusion
& KAN
& 0.004610
& 0.004980 \\
& KAN+SFML
& \textbf{0.003971}
& \textbf{0.004883} \\
\bottomrule
\end{tabular*}
\caption{Performance on five additional PDE benchmarks using KAN as
the backbone. Lower values are better, and the best result for each
metric is shown in bold.}
\label{tab:app_additional_pde_results}
\end{table}

SFML improves both metrics on all five benchmarks, reducing rMAE by
$13.9\%$--$84.4\%$. On Forced Fisher--KPP, it reduces rMAE and rRMSE by
$81.7\%$ and $83.2\%$, respectively. These results show that the gains of
SFML extend beyond the three core wave benchmarks.

\section{Backbone Architectures}
\label{app:backbones}

We evaluate SFML with QRes, PINNsFormer, PINNMamba, and KAN. For the
one-dimensional benchmarks, the input coordinate is
$\mathbf{z}=(x,t)$; for the two-dimensional wave benchmark, it is
$\mathbf{z}=(x,y,t)$. Each backbone produces a scalar field value.
QRes and KAN process coordinates pointwise, whereas PINNsFormer and
PINNMamba operate on coordinate sequences.

\subsection{QRes}
\label{app:backbone_qres}

QRes~\citep{bu2021quadratic} represents the solution with quadratic residual blocks. Given an
input feature $\mathbf{v}_{\ell}$, each block computes
\begin{equation}
    \mathbf{v}_{\ell+1}
    =
    \sigma\left(
        H_{\ell,1}(\mathbf{v}_{\ell})
        \odot
        H_{\ell,2}(\mathbf{v}_{\ell})
        +
        H_{\ell,1}(\mathbf{v}_{\ell})
    \right),
\label{eq:app_qres_block}
\end{equation}
where $H_{\ell,1}$ and $H_{\ell,2}$ are independent affine maps,
$\odot$ denotes elementwise multiplication, and $\sigma$ is the
sigmoid function. We use four QRes blocks with width 256, followed by
a linear scalar-output layer.

\subsection{PINNsFormer}
\label{app:backbone_pinnsformer}

PINNsFormer~\citep{ICLR2024_a6f27630} first maps each coordinate token to a
32-dimensional representation. Its nonlinear transformations use the
trainable wave activation
\begin{equation}
    \rho(z)
    =
    w_{1}\sin(z)+w_{2}\cos(z),
\label{eq:app_wave_activation}
\end{equation}
where $w_{1}$ and $w_{2}$ are learned scalars.

The model contains one encoder layer and one decoder layer with two
attention heads. The encoder applies self-attention and a residual
feed-forward block of dimensions
$32\rightarrow256\rightarrow256\rightarrow32$. The decoder uses the
embedded coordinate sequence as queries and the encoder representation
as keys and values. A final prediction head of dimensions
$32\rightarrow512\rightarrow512\rightarrow1$ maps each decoded token
to a scalar output.

\subsection{PINNMamba}
\label{app:backbone_pinnmamba}

PINNMamba~\citep{xu2025sub} replaces attention with a gated selective state-space block.
After a 32-dimensional coordinate embedding, the state-space branch
uses the recurrence
\begin{equation}
\begin{aligned}
    \mathbf{h}_{j}
    &=
    \overline{\mathbf{A}}_{j}
    \odot
    \mathbf{h}_{j-1}
    +
    \overline{\mathbf{B}}_{j}
    \odot
    \mathbf{x}_{j},\\
    \mathbf{y}_{j}
    &=
    \mathbf{C}_{j}^{\mathsf{T}}\mathbf{h}_{j}
    +
    \mathbf{D}\odot\mathbf{x}_{j},
\end{aligned}
\label{eq:app_pinnmamba_ssm}
\end{equation}
where the discretization coefficients and input-dependent projections
are learned from each token.

A second branch applies a linear projection followed by the wave
activation in Eq.~\eqref{eq:app_wave_activation}. The two branches are
combined by elementwise multiplication, projected back to the model
dimension, and added to the block input through a residual connection.
We use one state-space layer with inner dimension 32, state dimension
8, and time-step rank 8. The output head has dimensions
$32\rightarrow512\rightarrow512\rightarrow1$.

\subsection{KAN}
\label{app:backbone_kan}

KAN~\citep{liu2025kan} replaces scalar node activations with learnable univariate
functions on network edges. Each numerical edge function has the form
\begin{equation}
    \phi_{\ell,ij}(z)
    =
    s_{\ell,ij}^{\mathrm{base}}\,b(z)
    +
    s_{\ell,ij}^{\mathrm{spline}}\,
    S_{\ell,ij}(z),
\label{eq:app_kan_edge}
\end{equation}
where $b$ is the SiLU base function, $S_{\ell,ij}$ is a trainable
B-spline, and the two scale coefficients are learned. The one-dimensional benchmarks use width $[2,5,5,1]$, while the
two-dimensional wave benchmark uses width $[3,5,5,1]$. All KAN models use five spline-grid intervals and spline
order $k=3$. No pruning or symbolic conversion is applied in the
reported experiments.

\section{Experimental Protocol and Implementation Details}
\label{app:experimental_details}

\subsection{Training and Evaluation Setup}
\label{app:training_evaluation_setup}

Following the benchmark protocol of
PINNMamba~\citep{xu2025sub}, the one-dimensional benchmarks
in the original eight-PDE suite are trained on a uniform
$101\times101$ space--time grid.
Except for KdV, they are evaluated on the same grid.
For KdV, prediction errors are computed against the numerical
reference solution on its native $512\times201$ space--time grid. The two-dimensional wave equation is trained on an
$11\times11\times51$ grid and evaluated on a denser
$81\times81\times101$ grid. A coarser training discretization is used
for this benchmark because full-batch second-order automatic
differentiation on the denser three-dimensional space--time grid would
incur prohibitive memory consumption. The denser evaluation grid also
assesses the learned solution at coordinates not used for residual
optimization. For the original eight-PDE benchmark suite,
all models are trained for 1,000 full-batch outer L-BFGS
steps with strong-Wolfe line search~\citep{liu1989limited}.
The backbone, BSR branch, and FMR constraint network are optimized
jointly whenever the corresponding modules are enabled.

For soft-constraint models, the training objective is
\begin{equation}
    \mathcal{L}_{\mathrm{soft}}
    =
    \mathcal{L}_{r}
    +
    \mathcal{L}_{\mathrm{IC}}
    +
    10\mathcal{L}_{\mathrm{BC}}
    +
    \lambda_{\mathrm{aux}}
    \mathcal{L}_{\mathrm{aux}},
\label{eq:app_soft_objective}
\end{equation}
where $\mathcal{L}_{r}$ denotes the PDE residual loss and
$\mathcal{L}_{\mathrm{aux}}$ denotes an optional
backbone-specific objective. For the wave benchmarks,
\begin{equation}
    \mathcal{L}_{\mathrm{IC}}
    =
    \mathcal{L}_{\mathrm{IC,disp}}
    +
    \mathcal{L}_{\mathrm{IC,vel}},
\label{eq:app_wave_ic_objective}
\end{equation}
with unit weight assigned to each term. For the first-order-in-time
benchmarks, $\mathcal{L}_{\mathrm{IC}}$ denotes the initial-value
loss.

Since FMR satisfies the encoded initial and boundary conditions by
construction, its objective excludes the corresponding penalties:
\begin{equation}
    \mathcal{L}_{\mathrm{FMR}}
    =
    \mathcal{L}_{r}
    +
    \lambda_{\mathrm{aux}}
    \mathcal{L}_{\mathrm{aux}}.
\label{eq:app_fmr_objective}
\end{equation}
The auxiliary term is included only when required by the backbone.
For PINNMamba, it is instantiated as
\begin{equation}
    \lambda_{\mathrm{aux}}
    \mathcal{L}_{\mathrm{aux}}
    =
    \frac{\lambda_{\mathrm{seq}}}
    {K_{\mathrm{seq}}}
    \mathcal{L}_{\mathrm{seq}},
    \qquad
    \lambda_{\mathrm{seq}}=0.1.
\label{eq:app_sequence_objective}
\end{equation}
This term is included in both the soft-constraint and FMR objectives.
For backbones without an auxiliary objective,
$\lambda_{\mathrm{aux}}\mathcal{L}_{\mathrm{aux}}=0$. Performance
is measured by rMAE and rRMSE on the evaluation grids; sequence models
use the prediction of the first token.
For predictions $\{\widehat{u}_i\}_{i=1}^{n}$ and reference values
$\{u_i\}_{i=1}^{n}$, the evaluation metrics are
\begin{equation}
\begin{aligned}
    \mathrm{rMAE}
    &=
    \frac{\sum_{i=1}^{n}
    |\widehat{u}_i-u_i|}
    {\sum_{i=1}^{n}|u_i|},\\
    \mathrm{rRMSE}
    &=
    \left(
    \frac{\sum_{i=1}^{n}
    (\widehat{u}_i-u_i)^2}
    {\sum_{i=1}^{n}u_i^2}
    \right)^{1/2}.
\end{aligned}
\label{eq:app_evaluation_metrics}
\end{equation}

\subsection{Model and Module Configurations}
\label{app:module_configurations}
\noindent\textbf{Sequence-model configuration.}
PINNsFormer and PINNMamba use coordinate sequences of length
$K_{\mathrm{seq}}=7$ with temporal spacing $\Delta t=0.01$.
For the two-dimensional wave benchmark, consecutive training time
levels are separated by two sequence steps. PINNMamba additionally uses the sequence-consistency objective defined
in Eq.~\eqref{eq:app_sequence_objective}, where
$\mathcal{L}_{\mathrm{seq}}$ penalizes disagreement between predictions
associated with the same physical coordinate and time~\citep{xu2025sub}.

\noindent\textbf{BSR configuration.}
The BSR branch uses Fourier scales
$\mathcal{S}=\{1,2,4,8\}$ with Fourier mapping size $K=16$
per scale. For each scale $s_{\ell}\in\mathcal{S}$, we sample
\begin{equation}
    \mathbf{B}_{\ell}
    =
    2\pi s_{\ell}\widetilde{\mathbf{B}}_{\ell},
    \qquad
    [\widetilde{\mathbf{B}}_{\ell}]_{ij}
    \sim
    \mathcal{N}(0,1),
\label{eq:app_bsr_projection}
\end{equation}
where
$\widetilde{\mathbf{B}}_{\ell}\in\mathbb{R}^{d_z\times K}$.
The projection matrices are sampled once and kept fixed during
optimization. The resulting Fourier features are processed by a
two-hidden-layer network of width 64 with the trainable wave activation
defined in Eq.~\eqref{eq:app_wave_activation}. The spectral correction
is controlled by a learned scalar sigmoid gate whose logit is
initialized to $-2$. 

\noindent\textbf{IFeF-RFF baseline.}
Existing frequency-aware PINN methods often integrate spectral enhancement with additional architectural or training components, making it difficult to isolate
the contribution of the spectral component under a common backbone
and optimization protocol. We therefore select IFeF-RFF~\citep{wu2025iterative} as a
module-level baseline whose latent Fourier-feature construction can
be applied consistently across heterogeneous backbones.
Following the representation design of IFeF-PINN~\citep{wu2025iterative}, we apply Gaussian
random Fourier features to the latent representation immediately
before the final output mapping and use a trainable linear readout to
produce the Fourier-feature correction. The same construction is
applied to QRes, PINNsFormer, PINNMamba, and KAN. For controlled
module-level comparison, IFeF-RFF, IFeF-RFF+Gate, and BSR use the
same backbone initialization, collocation points, FMR
parameterization, single-stage full-batch L-BFGS protocol, and
training budget. The gated variant uses the same scalar sigmoid-gate
configuration as BSR, allowing the effect of gating to be separated
from the spectral enrichment mechanism. 

\noindent\textbf{FMR configuration.}
The FMR constraint network contains three hidden layers of width 32
with tanh activations. The projected envelope is scaled by a fixed
factor of $10$ for numerical calibration, without altering its
homogeneous constraints. The reference participation coefficient is
fixed at $\alpha=0.5$ across all benchmarks.

\subsection{Parameter Sensitivity Analysis}
\label{app:parameter_sensitivity}

\begin{figure}[!t]
    \centering
    \iflatexml
\includegraphics[
        width=0.95\columnwidth
    ]{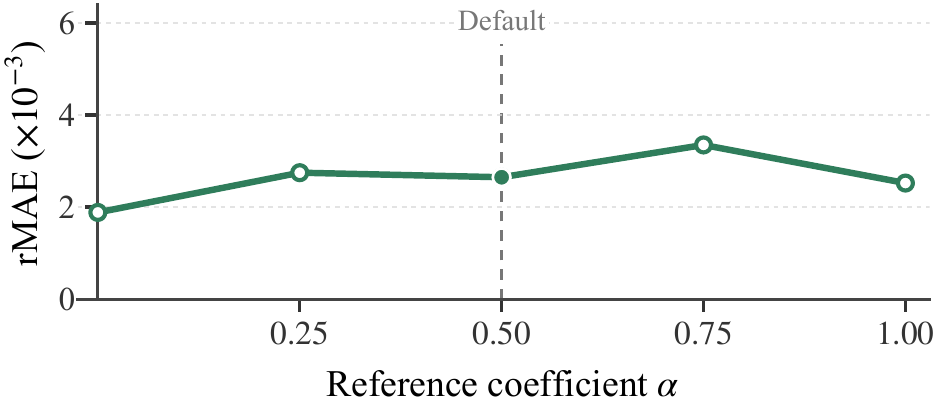}
\else
\includegraphics[
        width=0.95\columnwidth
    ]{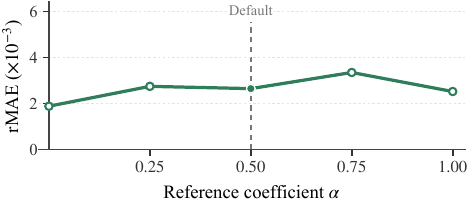}
\fi
    \caption{
    Sensitivity to $\alpha$ on 1D Wave using KAN.
    }
\label{fig:alpha_sensitivity}
\end{figure}

Figure~\ref{fig:alpha_sensitivity} shows that performance remains
stable across $\alpha\in[0,1]$. The dashed line marks the fixed default
$\alpha=0.5$.

\section{Detailed Construction and Analysis of FMR}
\label{app:fmr_details}

\subsection{Explicit Interpolation-Residual Operators}
\label{app:fmr_operators}

Let $s$ denote a sufficiently smooth unconstrained neural field. The
following operators remove the traces associated with the prescribed
initial and boundary conditions~\citep{gagliardo1957caratterizzazioni,gordon1971blending,
gordon1973transfinite}.

\noindent\textbf{Temporal value residual.}
For problems with a prescribed initial value, we define
\begin{equation}
    \mathcal{Z}_{t}[s](\mathbf{x},t)
    =
    s(\mathbf{x},t)
    -
    s(\mathbf{x},0).
\label{eq:temporal_value_residual}
\end{equation}
It follows directly that
\begin{equation}
    \mathcal{Z}_{t}[s](\mathbf{x},0)=0.
\label{eq:temporal_value_property}
\end{equation}

\noindent\textbf{Temporal Hermite residual.}
When both the initial value and the initial time derivative are
prescribed, we use
\begin{equation}
\begin{aligned}
    \mathcal{H}_{t}[s](\mathbf{x},t)
    =
    s(\mathbf{x},t)
    -
    s(\mathbf{x},0)
    -
    t\,\partial_t s(\mathbf{x},0).
\end{aligned}
\label{eq:temporal_hermite_residual}
\end{equation}
This operator satisfies
\begin{equation}
\begin{aligned}
    \mathcal{H}_{t}[s](\mathbf{x},0)
    &=0,\\
    \partial_t\mathcal{H}_{t}[s](\mathbf{x},0)
    &=0.
\end{aligned}
\label{eq:temporal_hermite_properties}
\end{equation}

\noindent\textbf{Spatial Lagrange residual.}
Let $x\in[a,b]$, and let $\boldsymbol{\xi}$ denote the remaining
coordinates. The two-sided Dirichlet residual is
\begin{equation}
\begin{aligned}
\mathcal{L}_{[a,b]}^{x}[f](x,\boldsymbol{\xi})
=
f(x,\boldsymbol{\xi})
&-
\frac{b-x}{b-a}f(a,\boldsymbol{\xi})\\
&-
\frac{x-a}{b-a}f(b,\boldsymbol{\xi}).
\end{aligned}
\label{eq:spatial_lagrange_residual}
\end{equation}
By construction,
\begin{equation}
\begin{aligned}
    \mathcal{L}_{[a,b]}^{x}[f](a,\boldsymbol{\xi})
    &=
    0,\\
    \mathcal{L}_{[a,b]}^{x}[f](b,\boldsymbol{\xi})
    &=
    0.
\end{aligned}
\label{eq:spatial_lagrange_properties}
\end{equation}
For unit spatial intervals, we write
$\mathcal{L}_{x}=\mathcal{L}_{[0,1]}^{x}$ and define
$\mathcal{L}_{y}$ analogously.

\noindent\textbf{Endpoint-value matching projection.}
For endpoint-value equality constraints on $x\in[a,b]$, we define
\begin{equation}
\begin{aligned}
\Pi_{[a,b]}^{x}[f](x,\boldsymbol{\xi})
=
f(x,\boldsymbol{\xi})
-
\frac{x-a}{b-a}
\left[
f(b,\boldsymbol{\xi})
-
f(a,\boldsymbol{\xi})
\right].
\end{aligned}
\label{eq:periodic_value_projection}
\end{equation}
The projected field satisfies
\begin{equation}
    \Pi_{[a,b]}^{x}[f](a,\boldsymbol{\xi})
    =
    \Pi_{[a,b]}^{x}[f](b,\boldsymbol{\xi}).
\label{eq:periodic_value_property}
\end{equation}
This projection preserves the prescribed endpoint condition. All four
operators are linear in their input fields. In the task-specific
constructions below, they are composed in an order that preserves the
previously removed temporal and spatial traces.

\subsection{Composition of Constraint-Compatible Operators}
\label{app:fmr_composition}

The operators in Section~\ref{app:fmr_operators} are composed in the same order as in the implementation.

\noindent\textbf{Initial displacement, initial velocity, and
one-dimensional Dirichlet boundaries.}
For the one-dimensional wave problems, the projected envelope is
\begin{equation}
    q_{\psi}
    =
    \mathcal{L}_{x}
    \mathcal{H}_{t}
    [s_{\psi}].
\label{eq:composition_wave_1d}
\end{equation}
The temporal Hermite residual first removes the initial value and
initial time derivative. The subsequent spatial projection preserves
these temporal traces because it combines fields evaluated at the same
time. Hence,
\begin{equation}
\begin{aligned}
    q_{\psi}(x,0) &= 0, &
    \partial_t q_{\psi}(x,0) &= 0,\\
    q_{\psi}(0,t) &= 0, &
    q_{\psi}(1,t) &= 0.
\end{aligned}
\label{eq:composition_wave_1d_properties}
\end{equation}

\noindent\textbf{Initial displacement, initial velocity, and
two-dimensional Dirichlet boundaries.}
For the two-dimensional wave problem, the spatial projections are
applied successively:
\begin{equation}
    q_{\psi}
    =
    \mathcal{L}_{y}
    \mathcal{L}_{x}
    \mathcal{H}_{t}
    [s_{\psi}].
\label{eq:composition_wave_2d}
\end{equation}
After applying $\mathcal{L}_{x}$, the intermediate field vanishes at
$x=0$ and $x=1$ for every $(y,t)$. Applying $\mathcal{L}_{y}$ retains
these zero traces because all terms in the $y$-projection already
vanish on the two $x$-boundaries. The temporal traces are preserved by
the same argument. Therefore,
\begin{equation}
\begin{aligned}
    q_{\psi}(x,y,0) &= 0, &
    \partial_t q_{\psi}(x,y,0) &= 0,\\
    q_{\psi}(0,y,t) &= q_{\psi}(1,y,t)=0,\\
    q_{\psi}(x,0,t) &= q_{\psi}(x,1,t)=0.
\end{aligned}
\label{eq:composition_wave_2d_properties}
\end{equation}

\noindent\textbf{Initial value and one-dimensional Dirichlet
boundaries.}
For first-order-in-time problems with two prescribed endpoint values,
we use
\begin{equation}
    q_{\psi}
    =
    \mathcal{L}_{x}
    \mathcal{Z}_{t}
    [s_{\psi}].
\label{eq:composition_value_dirichlet}
\end{equation}
The temporal residual makes the input to $\mathcal{L}_{x}$ identically
zero at $t=0$, including at both spatial endpoints. Consequently,
\begin{equation}
    q_{\psi}(x,0)=0,
    \qquad
    q_{\psi}(0,t)=q_{\psi}(1,t)=0.
\label{eq:composition_value_dirichlet_properties}
\end{equation}
This construction is used for the Heat, Forced Fisher--KPP,
diffusion--sorption, and advection--diffusion benchmarks.

\noindent\textbf{Initial value and endpoint-value equality.}
For tasks with an endpoint-value equality constraint on
$x\in[a,b]$, we use
\begin{equation}
    q_{\psi}
    =
    \Pi_{[a,b]}^{x}
    \mathcal{Z}_{t}
    [s_{\psi}].
\label{eq:composition_value_periodic}
\end{equation}
It satisfies
\begin{equation}
    q_{\psi}(x,0)=0,
    \qquad
    q_{\psi}(a,t)=q_{\psi}(b,t).
\label{eq:composition_value_periodic_properties}
\end{equation}
For KdV, where $[a,b]=[-1,1]$, endpoint-value equality must be
preserved by both factors in the multiplicative correction. We
therefore also project the BSR-enhanced neural field. Let
$\boldsymbol{\vartheta}=(\theta,\phi,\gamma)$ collect the parameters
of the backbone and BSR, and write
$N_{\boldsymbol{\vartheta}}$ for $N_{\theta,\phi,\gamma}$:
\begin{equation}
    \widetilde{N}_{\boldsymbol{\vartheta}}
    =
    \Pi_{[a,b]}^{x}
    [N_{\boldsymbol{\vartheta}}].
\label{eq:periodic_modulation_projection}
\end{equation}
The KdV predictor then follows the same affine FMR template:
\begin{equation}
    u
    =
    g_{\mathrm{KdV}}
    +
    q_{\psi}
    \left(
        \alpha+
        \widetilde{N}_{\boldsymbol{\vartheta}}
    \right).
\label{eq:kdv_fmr_predictor}
\end{equation}
Since
$g_{\mathrm{KdV}}(a)=g_{\mathrm{KdV}}(b)$,
$q_{\psi}(a,t)=q_{\psi}(b,t)$, and
$\widetilde{N}_{\boldsymbol{\vartheta}}(a,t)
=
\widetilde{N}_{\boldsymbol{\vartheta}}(b,t)$,
the resulting predictor satisfies
\begin{equation}
    u(a,t)=u(b,t).
\label{eq:periodic_predictor_property}
\end{equation}

\subsection{Task-Specific FMR Instantiations}
\label{app:fmr_task_specific}

\begin{table*}[t]
\centering
\small
\begin{tabular*}{\textwidth}{
@{\extracolsep{\fill}}
llll
@{}
}
\toprule
Benchmark
& Lifting
& Feasible envelope $q_{\psi}$
& Neural modulation field \\
\midrule
1D Wave
& $g_{\mathrm{w}}(x)$
& $\mathcal{L}_{x}\mathcal{H}_{t}[s_{\psi}]$
& $N_{\boldsymbol{\vartheta}}$ \\

Forced Wave
& $g_{\mathrm{w}}(x)$
& $\mathcal{L}_{x}\mathcal{H}_{t}[s_{\psi}]$
& $N_{\boldsymbol{\vartheta}}$ \\

2D Wave
& $g_{\mathrm{2w}}(x,y)$
& $\mathcal{L}_{y}\mathcal{L}_{x}
   \mathcal{H}_{t}[s_{\psi}]$
& $N_{\boldsymbol{\vartheta}}$ \\

Heat
& $g_{\mathrm{heat}}(x)$
& $\mathcal{L}_{x}\mathcal{Z}_{t}[s_{\psi}]$
& $N_{\boldsymbol{\vartheta}}$ \\

Diffusion--sorption
& $g_{\mathrm{ds}}(x)$
& $\mathcal{L}_{x}\mathcal{Z}_{t}[s_{\psi}]$
& $N_{\boldsymbol{\vartheta}}$ \\

Advection--diffusion
& $g_{\mathrm{ad}}(x)$
& $\mathcal{L}_{x}\mathcal{Z}_{t}[s_{\psi}]$
& $N_{\boldsymbol{\vartheta}}$ \\

Forced Fisher--KPP
& $g_{\mathrm{FKPP}}(x)$
& $\mathcal{L}_{x}\mathcal{Z}_{t}[s_{\psi}]$
& $N_{\boldsymbol{\vartheta}}$ \\

KdV
& $g_{\mathrm{KdV}}(x)$
& $\Pi_{[-1,1]}^{x}
   \mathcal{Z}_{t}[s_{\psi}]$
& $\widetilde{N}_{\boldsymbol{\vartheta}}$ \\
\bottomrule
\end{tabular*}
\caption{Task-specific FMR instantiations. The final predictor uses
the lifting function $g$, feasible envelope $q_{\psi}$, and neural
modulation field listed for each benchmark.}
\label{tab:task_specific_fmr}
\end{table*}

Substituting the task-specific lifting function and projected envelope
into the affine parameterization in the main paper yields the FMR
instantiation for each benchmark. We use the following lifting
functions:
\begin{equation}
\begin{aligned}
g_{\mathrm{w}}(x)
&=
\sin(\pi x)
+
\frac{1}{2}\sin(3\pi x),\\
g_{\mathrm{2w}}(x,y)
&=
g_{\mathrm{w}}(x)\sin(\pi y),\\
g_{\mathrm{heat}}(x)
&=
\sin(\pi x),\\
g_{\mathrm{ds}}(x)
&=
0.6+0.1\sin(\pi x),\\
g_{\mathrm{ad}}(x)
&=
0.1\sin(\pi x),\\
g_{\mathrm{FKPP}}(x)
&=
0.2\sin^{2}(\pi x),\\
g_{\mathrm{KdV}}(x)
&=
\cos(\pi x).
\end{aligned}
\label{eq:task_specific_liftings}
\end{equation}

Table~\ref{tab:task_specific_fmr} summarizes the corresponding
projected envelopes. The last column specifies the neural modulation
field used inside the affine modulation.

The 1D Wave and Forced Wave benchmarks share the same FMR
instantiation because their prescribed initial and boundary traces are
identical; the external forcing changes only the PDE residual. Heat,
Forced Fisher--KPP, diffusion--sorption, and advection--diffusion use
the same projected envelope but different lifting functions. For KdV, both the envelope and neural modulation field are projected
onto the endpoint-value-matching subspace, ensuring preservation of
the prescribed endpoint condition.

\subsection{Complete Feasibility Proof}
\label{app:fmr_complete_proof}

The task-specific constructions involve two types of constraints:
prescribed traces and endpoint-value equality. We establish their
preservation separately.

\noindent\textbf{Proposition 1 (Preservation of prescribed traces).}
Consider a prescribed trace
\begin{equation}
    D^{\boldsymbol{\beta}}u
    \big|_{\Gamma}
    =
    c
\label{eq:prescribed_derivative_trace}
\end{equation}
on a temporal or spatial manifold $\Gamma$. Suppose that
\begin{equation}
    D^{\boldsymbol{\beta}}g
    \big|_{\Gamma}
    =
    c
\label{eq:lifting_prescribed_trace}
\end{equation}
and that the feasible envelope satisfies
\begin{equation}
    D^{\boldsymbol{\gamma}}q_{\psi}
    \big|_{\Gamma}
    =
    0,
    \qquad
    \boldsymbol{\gamma}
    \leq
    \boldsymbol{\beta},
\label{eq:vanishing_trace_condition}
\end{equation}
where the inequality between multi-indices is understood
componentwise. Then, for any sufficiently smooth modulation field
$h$,
\begin{equation}
    u
    =
    g+q_{\psi}h
\label{eq:feasible_modulation}
\end{equation}
satisfies the trace in
Eq.~\eqref{eq:prescribed_derivative_trace}.

\noindent\emph{Proof.}
The multivariate Leibniz rule gives
\begin{equation}
\begin{aligned}
D^{\boldsymbol{\beta}}
\left(q_{\psi}h\right)
=
\sum_{\boldsymbol{\gamma}\leq\boldsymbol{\beta}}
\binom{\boldsymbol{\beta}}{\boldsymbol{\gamma}}
D^{\boldsymbol{\gamma}}q_{\psi}\,
D^{\boldsymbol{\beta}-\boldsymbol{\gamma}}h.
\end{aligned}
\label{eq:leibniz_modulation}
\end{equation}
Restricting this identity to $\Gamma$ and applying
Eq.~\eqref{eq:vanishing_trace_condition} yields
\begin{equation}
    D^{\boldsymbol{\beta}}
    \left(q_{\psi}h\right)
    \big|_{\Gamma}
    =
    0.
\label{eq:homogeneous_modulated_trace}
\end{equation}
Therefore,
\begin{equation}
\begin{aligned}
D^{\boldsymbol{\beta}}u
\big|_{\Gamma}
&=
D^{\boldsymbol{\beta}}g
\big|_{\Gamma}
+
D^{\boldsymbol{\beta}}
\left(q_{\psi}h\right)
\big|_{\Gamma} \\
&=
c.
\end{aligned}
\label{eq:constraint_preservation_result}
\end{equation}

\noindent\textbf{Proposition 2 (Preservation of endpoint-value
equality).}
Let $x\in[a,b]$, and let $\boldsymbol{\xi}$ collect the remaining
coordinates. Suppose that
\begin{equation}
\begin{aligned}
g(a,\boldsymbol{\xi})
&=
g(b,\boldsymbol{\xi}),\\
q_{\psi}(a,\boldsymbol{\xi})
&=
q_{\psi}(b,\boldsymbol{\xi}),\\
h(a,\boldsymbol{\xi})
&=
h(b,\boldsymbol{\xi}).
\end{aligned}
\label{eq:periodic_factor_conditions}
\end{equation}
Then $u=g+q_{\psi}h$ satisfies
\begin{equation}
    u(a,\boldsymbol{\xi})
    =
    u(b,\boldsymbol{\xi}).
\label{eq:periodic_predictor_result}
\end{equation}

\noindent\emph{Proof.}
Using Eq.~\eqref{eq:periodic_factor_conditions},
\begin{equation}
\begin{aligned}
u(a,\boldsymbol{\xi})-u(b,\boldsymbol{\xi})
&=
g(a,\boldsymbol{\xi})-g(b,\boldsymbol{\xi})\\
&\quad+
q_{\psi}(a,\boldsymbol{\xi})h(a,\boldsymbol{\xi})
-
q_{\psi}(b,\boldsymbol{\xi})h(b,\boldsymbol{\xi})\\
&=
0.
\end{aligned}
\end{equation}

\noindent\textbf{Corollary 1 (Feasibility of the complete SFML
predictor).}
Let $\boldsymbol{\vartheta}=(\theta,\phi,\gamma)$ collect the
parameters of the backbone and BSR. For benchmarks without
endpoint-value equality constraints, set
\begin{equation}
    h_{\boldsymbol{\vartheta}}
    =
    \alpha+N_{\boldsymbol{\vartheta}},
\label{eq:nonperiodic_SFML_modulation}
\end{equation}
and for the KdV benchmark with endpoint-value equality, set
\begin{equation}
    h_{\boldsymbol{\vartheta}}
    =
    \alpha+
    \widetilde{N}_{\boldsymbol{\vartheta}},
\label{eq:periodic_SFML_modulation}
\end{equation}
where $\widetilde{N}_{\boldsymbol{\vartheta}}$ is defined in
Eq.~\eqref{eq:periodic_modulation_projection}.
The operator compositions in
Section~\ref{app:fmr_composition} satisfy the hypotheses of
Proposition~1, while the endpoint-value-matching construction
satisfies the hypotheses of Proposition~2. Consequently, every FMR
instantiation in Table~\ref{tab:task_specific_fmr} preserves its
encoded initial and boundary conditions for arbitrary trainable
parameters.

The corresponding condition residuals therefore vanish identically
in the continuous parameterization and their penalty terms can be
removed from the training objective.

\section{Full IC--BC Gradient Conflict Results}
\label{app:gradient_conflict}
The main paper presents PINNMamba on 1D Wave as a representative
example of the gradient interactions induced by soft-constraint
training. Here, we report the corresponding initial-condition
(IC) and boundary-condition (BC) gradient conflict results for all
four backbones and three wave-dominated benchmarks.

Following the pairwise gradient cosine similarity defined in the main
paper, we recompute the full-batch objective components after outer
L-BFGS steps $1,20,40,\ldots,1000$, yielding 51 diagnostic
checkpoints per run. At each checkpoint, the gradient of each
objective is computed with respect to all trainable parameters of the
backbone and BSR. Parameterwise gradients are flattened and
concatenated into a single vector; gradients of parameters unused by
an objective are represented by zeros. The IC objective combines the
initial-displacement and initial-velocity terms, while the BC
objective follows the boundary weight used during training. Cosine
similarities are computed with numerical tolerance of $10^{-12}$, and
Table~\ref{tab:app_ic_bc_gradient_conflict} reports their arithmetic
mean over all valid checkpoints. Negative values indicate conflicting
descent directions, with values closer to $-1$ indicating stronger
conflict.

\begin{table}[t]
\centering
\small
\begin{tabular*}{\columnwidth}{
@{\extracolsep{\fill}}
lccc
@{}
}
\toprule
Backbone
& 1D Wave
& Forced Wave
& 2D Wave \\
\midrule
QRes
& $-0.9999$
& $-0.8983$
& $-1.0000$ \\
PINNsFormer
& $-0.9952$
& $-0.9522$
& $-0.7760$ \\
PINNMamba
& $-0.9871$
& $-0.9270$
& $-0.9062$ \\
KAN
& $-0.7315$
& $-0.9693$
& $-0.8642$ \\
\bottomrule
\end{tabular*}
\caption{Mean cosine similarity between the initial-condition and
boundary-condition gradients for the BSR-enhanced models under
soft-constraint training. More negative values indicate stronger
gradient conflict.}
\label{tab:app_ic_bc_gradient_conflict}
\end{table}

As shown in Table~\ref{tab:app_ic_bc_gradient_conflict}, the IC--BC
gradient cosine similarity is negative in all twelve
backbone--task combinations, ranging from $-1.0000$ to $-0.7315$.
The conflict is nearly antiparallel for QRes on both 1D Wave and
2D Wave, as well as for PINNsFormer and PINNMamba on 1D Wave.
Even the least negative value, obtained by KAN on 1D Wave, remains
substantially below zero. The same pattern is observed for both
pointwise backbones and sequence-based backbones, and across
one-dimensional, forced, and two-dimensional wave dynamics.

These results show that the IC--BC conflict observed in the
representative example of the main paper is not restricted to a
particular architecture or benchmark. Rather, incompatible condition
gradients persist throughout the BSR-enhanced models when the original
soft-constraint objective is retained. Together with the Base-to-BSR
comparison in the main paper, the full results support the conclusion
that expanding spectral capacity alone does not resolve the underlying
coupled optimization problem. FMR addresses this issue by enforcing
the IC and BC traces by construction and removing their corresponding
penalty gradients from the training objective.

\section{Handcrafted Hard-Constraint Baselines}
\label{app:hard_constraint_baselines}
\noindent\textbf{Comparison Scope.}
Under soft-constraint training, the PDE residual, initial-condition
(IC), and boundary-condition (BC) objectives are optimized jointly.
Our gradient analysis shows that the most severe directional conflict
often occurs between the IC and BC objectives. Unlike ordinary
multi-task objectives, however, the IC and BC are not competing
preferences: they are prescribed physical conditions that must be
satisfied simultaneously by the target solution. When their gradients
are nearly antiparallel, the set of update directions that decrease
both penalties becomes severely restricted; in the exactly
antiparallel case, no nonzero first-order direction can decrease both
objectives simultaneously.

Representative gradient-conflict methods, such as ConFIG and
projection-based gradient surgery, address this problem by modifying
the loss-specific gradients before the parameter update
~\citep{liu2025config,yu2020gradient}. These methods are formulated
within first-order optimization: ConFIG constructs a conflict-free
update from the individual gradients, while projection-based methods
remove their conflicting components. Their standard implementations
are coupled with Adam- or SGD-type update rules and are not directly
transferable as drop-in components to our full-batch L-BFGS optimizer
with strong-Wolfe line search. Incorporating such modified gradients
would require redesigning the quasi-Newton and line-search procedure,
thereby changing the optimization protocol rather than isolating the
effect of the constraint formulation.

More fundamentally, gradient coordination only negotiates among the
IC and BC penalty gradients; it does not guarantee that either
prescribed condition is satisfied exactly. This distinction is
critical in our setting because suppressing or compromising either
condition does not resolve the underlying feasibility requirement.
FMR instead embeds both conditions into the solution
parameterization, making their residuals identically zero and removing
the corresponding gradients from optimization.

Accordingly, our controlled constraint comparison focuses on exactly
feasible parameterizations. We compare FMR with handcrafted
hard-constraint formulations that satisfy the same IC and BC exactly
and can be trained using identical backbones, collocation points,
random seeds, optimizers, and training budgets. This setup controls
for exact feasibility and isolates the difference between fixed
handcrafted feasible geometries and the learnable feasible
parameterization introduced by FMR. Complementary method-level comparisons with ConFIG
and other representative approaches are provided in
Section~\ref{app:full_method_comparisons}.

\noindent\textbf{Handcrafted Hard-Constraint Baselines.}
For the constraint-formulation comparison on Forced Wave, all
handcrafted fixed-envelope and FMR variants use identical backbones,
collocation points, random seeds, optimizers, and training budgets.
BSR is disabled for all variants to isolate the effect of the
constraint-enforcement parameterization. The handcrafted variants
retain the original backbone predictor with a prescribed fixed
envelope, whereas FMR uses a learnable projected feasible envelope.
For all handcrafted hard-constraint baselines, the solution is
parameterized as
\begin{equation}
u_{\theta}^{B}(x,t)
=
g(x)+B(x,t)N_{\theta}(x,t),
\end{equation}
where
\begin{equation}
g(x)
=
\sin(\pi x)
+
\frac{1}{2}\sin(3\pi x).
\end{equation}
The polynomial envelope follows classical neural-form
constructions~\citep{lagaris1998artificial,lagari2020systematic},
whereas the exponential and trigonometric envelopes follow the
auxiliary-function families studied in
AT-PINN-HC~\citep{chen2025pinn}.
We consider the following three fixed envelopes:
\begin{align}
B_{\mathrm{poly}}(x,t)
&=
t^2x(1-x),\\
B_{\mathrm{exp}}(x,t)
&=
(1-e^{-t})^2x(1-x),\\
B_{\mathrm{trig}}(x,t)
&=
t^2\sin(\pi x).
\end{align}
All three envelopes satisfy
$B(x,0)=\partial_t B(x,0)=0$ and
$B(0,t)=B(1,t)=0$, thereby preserving the prescribed initial
displacement, zero initial velocity, and homogeneous Dirichlet
boundary conditions exactly.

\section{Computational Cost}
\label{app:computational_cost}
\subsection{Computational Cost on 1D Wave}
\label{app:computational_cost_1d}
Table~\ref{tab:computational_cost} shows that the complete framework
increases the parameter count by only 5.2\%, while peak memory
increases from 15,183 to 21,185 MiB. Under the same hardware and
training protocol, the observed training time decreases by 25.1\%,
from 9,254 to 6,931 seconds.

\begin{table}[!t]
\centering
\small
\begin{tabular*}{\columnwidth}{
@{\extracolsep{\fill}}
lrrr
@{}
}
\toprule
Variant
& \#Params
& \shortstack{Training\\Time (s)}
& \shortstack{Peak Memory\\(MiB)} \\
\midrule
Base
& 285,763
& 9,254
& 15,183 \\
+ BSR
& 298,249
& 5,680
& 16,986 \\
+ FMR
& 288,004
& 7,187
& 19,086 \\
+ BSR + FMR
& 300,490
& 6,931
& 21,185 \\
\bottomrule
\end{tabular*}
\caption{Computational cost on 1D Wave using PINNMamba. All variants
are evaluated under the same training protocol on a single NVIDIA
A40 GPU.}
\label{tab:computational_cost}
\end{table}

\subsection{Computational Cost on 2D Wave}
\label{app:computational_cost_2d}

To further investigate the computational overhead of SFML
in higher-dimensional settings, we evaluate its peak GPU
memory consumption and training time on 2D Wave using
KAN and PINNsFormer as representative pointwise and
sequence-based backbones, respectively.

\begin{table}[t]
\centering
\small
\setlength{\tabcolsep}{3pt}
\begin{tabular*}{\columnwidth}{
@{\extracolsep{\fill}}lcccc@{}
}
\toprule
& \multicolumn{2}{c}{Memory (GiB)}
& \multicolumn{2}{c}{Time (min)} \\
\cmidrule(lr){2-3}
\cmidrule(lr){4-5}
Backbone & Base & SFML & Base & SFML \\
\midrule
KAN
& 0.605 & 1.480
& 107.32 & \textbf{50.60} \\
PINNsFormer
& 22.57 & 30.10
& 153.99 & \textbf{109.42} \\
\bottomrule
\end{tabular*}
\caption{Computational cost on 2D Wave using KAN and
PINNsFormer. We report peak GPU memory consumption and
total training time with and without SFML.}
\label{tab:app_computational_cost_2d}
\end{table}

As shown in Table~\ref{tab:app_computational_cost_2d},
SFML reduces the training time of KAN and PINNsFormer
by $52.9\%$ and $28.9\%$, respectively.
The peak GPU memory increases from $0.605$ to $1.480$
GiB for KAN and from $22.57$ to $30.10$ GiB for
PINNsFormer.

Together with the results on 1D Wave, these observations
show that SFML can reduce training time despite the
additional computational and memory requirements of
its auxiliary branches. The results indicate a favorable
trade-off between prediction accuracy and training
efficiency in the evaluated settings.

\section{Additional Comparisons and Analysis}
\label{app:additional_comparisons}

\subsection{Backbone Compatibility of QRes on 2D Wave}
\label{app:qres_compatibility}

As reported in the main paper, the original QRes exhibits
poor performance on 2D Wave, with an rMAE of $1.0114$.
Although FMR reduces the error to $0.0144$, further
incorporating BSR increases it to $1.8750$. This observation
indicates that removing condition-penalty gradients alone
does not necessarily ensure effective spectral enhancement
for every backbone.

We hypothesize that the unrestricted quadratic modulation
in QRes may introduce complex frequency coupling, making
optimization difficult and limiting its compatibility
with the multiscale spectral features introduced by BSR.
To investigate this issue, we apply a rank-32 factorization
to the modulation matrix of QRes and evaluate the resulting
backbone with FMR and SFML.

\begin{table}[t]
\centering
\small
\begin{tabular*}{\columnwidth}{
@{\extracolsep{\fill}}lccc@{}
}
\toprule
QRes Variant & Base & + FMR & + SFML \\
\midrule
Original
& 1.0114 & \textbf{0.0144} & 1.8750 \\
Rank-32
& 0.0097 & 0.0016 & \textbf{0.0014} \\
\bottomrule
\end{tabular*}
\caption{Backbone compatibility analysis of QRes on
2D Wave. All results are reported in rMAE. The best
result for each backbone variant is shown in bold.}
\label{tab:app_qres_compatibility}
\end{table}

As shown in Table~\ref{tab:app_qres_compatibility},
the rank-32 factorization substantially improves the
original QRes backbone, reducing its rMAE from $1.0114$
to $0.0097$. With the rank-32 backbone, FMR further
reduces the error to $0.0016$, while the complete SFML
framework achieves $0.0014$.

These results suggest that the observed degradation
is associated with the compatibility between the
original quadratic backbone and spectral enhancement.
Once the backbone is adapted to the target problem,
SFML provides additional accuracy gains.

\subsection{Full-Method Comparisons}
\label{app:full_method_comparisons}

To further evaluate the competitiveness of SFML, we
conduct additional method-level comparisons on Forced
Wave with representative approaches addressing spectral
bias and optimization conflicts. Unlike the module-level
comparison in the main paper, these experiments evaluate
the complete formulations of Fourier PINNs
~\citep{cooley2024fourier}, IFeF-PINN
~\citep{wu2025iterative}, and ConFIG
~\citep{liu2025config}.

To investigate the influence of backbone architectures,
we additionally evaluate IFeF-PINN and ConFIG with their
original backbones replaced by KAN, while retaining
their respective methodological and optimization
components.

\begin{table}[t]
\centering
\small
\begin{tabular*}{\columnwidth}{
@{\extracolsep{\fill}}lc@{}
}
\toprule
Method & rMAE \\
\midrule
Fourier PINNs (full method) & 0.9657 \\
IFeF-PINN (full method) & 0.0083 \\
IFeF-PINN with KAN & 0.0039 \\
ConFIG (full method) & 0.2037 \\
ConFIG with KAN & 0.0431 \\
\midrule
KAN + FMR (Ours) & 0.0066 \\
KAN + SFML (Ours) & \textbf{0.0018} \\
\bottomrule
\end{tabular*}
\caption{Method-level comparisons on Forced Wave.
We evaluate complete competing methods and their
KAN-based variants where applicable.}
\label{tab:app_full_method_comparisons}
\end{table}

As shown in Table~\ref{tab:app_full_method_comparisons},
KAN+SFML achieves the lowest rMAE among the evaluated
methods. Although replacing the original backbones
with KAN improves both IFeF-PINN and ConFIG, their
resulting errors remain higher than that of KAN+SFML.

Compared with IFeF-PINN and its KAN-based variant,
KAN+SFML reduces rMAE by $78.3\%$ and $53.8\%$,
respectively. These results provide complementary
evidence for the effectiveness of jointly addressing
spectral representation and constraint-aware
optimization, beyond the controlled module-level
comparisons presented in the main paper.

\subsection{Comparisons with Adaptive Spectral Methods}
\label{app:adaptive_spectral_comparisons}

To further investigate the effectiveness of BSR,
we compare it with three representative spectral
representation approaches: adaptive Fourier bases
~\citep{cooley2024fourier}, spatially adaptive Fourier
feature encoding~\citep{liu2025diminishing}, and
multiscale Fourier feature mappings
~\citep{wang2021eigenvector}.

For a controlled comparison, we replace only the
spectral representation module while retaining KAN
as the backbone, the FMR parameterization, and the
same training settings. This experimental design
aims to isolate the contribution of different
spectral representation mechanisms under exact
constraint enforcement.

\begin{table}[t]
\centering
\small
\begin{tabular*}{\columnwidth}{
@{\extracolsep{\fill}}lcc@{}
}
\toprule
Spectral Module & rMAE & rRMSE \\
\midrule
\citet{cooley2024fourier} & 0.2965 & 0.3367 \\
\citet{liu2025diminishing} & 0.0044 & 0.0050 \\
\citet{wang2021eigenvector} & 0.1088 & 0.1254 \\
BSR (Ours) & \textbf{0.0018} & \textbf{0.0020} \\
\bottomrule
\end{tabular*}
\caption{Controlled spectral-module comparisons
on Forced Wave. All variants use KAN and the same
FMR parameterization.}
\label{tab:app_adaptive_spectral_comparisons}
\end{table}

As shown in Table~\ref{tab:app_adaptive_spectral_comparisons},
BSR achieves the lowest rMAE and rRMSE among the
evaluated spectral representation approaches.
Compared with the strongest competing spectral
module, BSR reduces rMAE from $0.0044$ to $0.0018$
and rRMSE from $0.0050$ to $0.0020$, corresponding
to reductions of $59.1\%$ and $60.0\%$, respectively.

Unlike spectral enhancement approaches that integrate
Fourier features into coordinate encodings or
internal network representations, BSR constructs an
independent spectral routing pathway and adaptively
integrates its output with the native backbone
prediction through a learnable gate. The results
support the effectiveness of this design under
the common FMR parameterization.

\subsection{Comparison with Theory of Functional Connections}
\label{app:tfc_comparison}

\noindent\textbf{Relationship to constrained expressions.}
The Theory of Functional Connections (TFC) constructs
constrained expressions that analytically satisfy
prescribed conditions. Its neural extensions, including
Deep TFC~\citep{leake2020deep} and Extreme TFC
~\citep{schiassi2021extreme}, incorporate trainable
function representations into such expressions to
solve differential equations.

For the linear trace constraints considered in the
main paper, let $\mathcal{C}$ denote the prescribed
constraint operator and let $\mathcal{E}$ be a
trace-extension operator satisfying
$\mathcal{C}\mathcal{E}=\mathcal{I}$ on compatible
trace data. The corresponding homogeneous projection is
\begin{equation}
    \mathcal{P}_{\mathcal{C}}
    =
    \mathcal{I}-\mathcal{E}\mathcal{C}.
    \label{eq:app_tfc_projection}
\end{equation}

A representative additive constrained expression
can be written as
\begin{equation}
    u_{\mathrm{TFC}}
    =
    g+\mathcal{P}_{\mathcal{C}}[f_{\theta}],
    \label{eq:app_tfc_parameterization}
\end{equation}
where $g$ satisfies the prescribed conditions and
$f_{\theta}$ is an unconstrained trainable function.

In contrast, FMR uses the projected neural field
as a learnable envelope that modulates an existing
neural PDE solver:
\begin{equation}
    q_{\psi}
    =
    \mathcal{P}_{\mathcal{C}}[s_{\psi}],
    \label{eq:app_tfc_fmr_envelope}
\end{equation}
\begin{equation}
    u_{\mathrm{FMR}}
    =
    g+q_{\psi}
    \left(\alpha+N_{\boldsymbol{\vartheta}}\right),
    \label{eq:app_tfc_fmr_parameterization}
\end{equation}
where $N_{\boldsymbol{\vartheta}}$ denotes the
backbone prediction, optionally enhanced by BSR.

For the constraint configurations satisfying the
conditions established in
Section~\ref{app:fmr_complete_proof}, the multiplicative
correction preserves the prescribed traces. Other
constraint configurations may require additional
projections or constraint-compatible constructions.

The distinction therefore lies not in the projection
principle itself, but in how the projected neural
field participates in the solution parameterization.
Whereas additive constrained expressions directly
project the trainable prediction, FMR learns a
constraint-compatible envelope that modulates the
prediction of an existing backbone. The affine
coefficient $\alpha$ additionally introduces a direct
participation pathway for the envelope.

\noindent\textbf{Task-dependent and learnable components.}
FMR retains task-dependent choices of the lifting
function $g$, the trace-extension operator
$\mathcal{E}$, and the composition of
constraint-compatible operators. These components
are specified according to the prescribed conditions,
as detailed in
Sections~\ref{app:fmr_operators}
and~\ref{app:fmr_task_specific}.

Once the constraint-compatible construction is
specified, the interior geometry of $q_{\psi}$
is learned jointly with the backbone and the
optional spectral router through optimization.
Thus, FMR avoids manually prescribing a fixed
interior envelope, rather than eliminating all
task-specific constraint design.

\noindent\textbf{Experimental comparison.}
To empirically investigate the difference between
the two parameterizations, we compare Extreme TFC
and FMR on Forced Wave using KAN as the backbone.
BSR is disabled in the FMR variant to focus on
the constraint-enforcement formulation.

\begin{table}[t]
\centering
\small
\begin{tabular*}{\columnwidth}{
@{\extracolsep{\fill}}lc@{}
}
\toprule
Method & rMAE \\
\midrule
KAN + Extreme TFC & 0.4807 \\
KAN + FMR (Ours) & \textbf{0.0066} \\
\bottomrule
\end{tabular*}
\caption{Comparison between Extreme TFC and FMR
on Forced Wave using KAN as the backbone.}
\label{tab:app_tfc_comparison}
\end{table}

As reported in Table~\ref{tab:app_tfc_comparison},
KAN+FMR achieves an rMAE of $0.0066$, compared
with $0.4807$ for KAN+Extreme TFC. The observed
error ratio is approximately \iflatexml 72.8 times\else $72.8\times$\fi.
These results suggest that the learnable
multiplicative parameterization provides a more
effective representation for the evaluated
Forced Wave problem.

\section{Extended Constraint Settings and Optimization Stability}
\label{app:extended_constraints}

\subsection{Bilateral Neumann Boundary Conditions}
\label{app:neumann_constraints}

For independent Neumann conditions, requiring lower-order
traces to vanish may unnecessarily restrict unspecified
boundary values. However, appropriate constraint-compatible
constructions need not impose such restrictions.

For bilateral Neumann conditions on $x\in[0,1]$,
we define the projection
\begin{equation}
\begin{aligned}
\mathcal{P}_{N}[f](x,t)
={}&f(x,t)\\
&-f_x(0,t)x(1-x)^2\\
&-f_x(1,t)x^2(x-1).
\end{aligned}
\label{eq:app_neumann_projection}
\end{equation}
This projection ensures
$\partial_x\mathcal{P}_{N}[f]|_{x=0,1}=0$
while leaving the endpoint values unchanged.

We evaluate FMR on 1D Wave with time-varying
bilateral Neumann conditions using KAN as the backbone.

\begin{table}[t]
\centering
\small
\begin{tabular*}{\columnwidth}{
@{\extracolsep{\fill}}lc@{}
}
\toprule
Method & rRMSE \\
\midrule
KAN & 0.0040 \\
KAN + FMR & \textbf{0.0019} \\
\bottomrule
\end{tabular*}
\caption{Performance on 1D Wave with time-varying
bilateral Neumann boundary conditions.}
\label{tab:app_neumann_results}
\end{table}

As shown in Table~\ref{tab:app_neumann_results},
FMR reduces rRMSE from $0.0040$ to $0.0019$.
The predicted boundary-value ranges at the two
endpoints are $2.0005$ and $1.9987$, respectively,
closely matching the exact range of $2.0000$.
These results support the applicability of FMR
to independent Neumann conditions without fixing
unspecified boundary values.

\subsection{Nonlinear Boundary Conditions}
\label{app:nonlinear_boundary}

The generality of FMR lies in its constraint-adaptive
feasible parameterization rather than in a specific
interpolation scheme. We investigate its applicability
to nonlinear boundary conditions of the form
\begin{equation}
u+\lambda u^3=b(t),
\qquad \lambda=1.
\end{equation}

As reported in Table~\ref{tab:app_extended_constraints},
FMR reduces rRMSE from $0.4066$ to $0.0070$,
demonstrating its effectiveness under the evaluated
nonlinear boundary condition.

\subsection{Moving-Boundary Domains}
\label{app:moving_boundary}

To evaluate FMR beyond fixed spatial domains,
we consider a time-dependent domain defined by
\begin{equation}
0<x<L(t),
\qquad
L(t)=1+0.1\sin^2(\pi t).
\end{equation}

As shown in Table~\ref{tab:app_extended_constraints},
FMR reduces rRMSE from $0.00050$ to $0.00005$,
supporting its applicability to moving-boundary domains.

\subsection{Nonlocal Constraints}
\label{app:nonlocal_constraints}

We further evaluate FMR under a nonlocal
integral constraint:
\begin{equation}
\int_0^1 u(x,t)\,\mathrm{d}x=0.
\end{equation}

\begin{table}[t]
\centering
\small
\begin{tabular*}{\columnwidth}{
@{\extracolsep{\fill}}lcc@{}
}
\toprule
Constraint
& \shortstack{Base\\rRMSE}
& \shortstack{Base + FMR\\rRMSE} \\
\midrule
Nonlinear boundary
& 0.4066 & \textbf{0.0070} \\
Moving boundary
& 0.00050 & \textbf{0.00005} \\
Nonlocal constraint
& 0.0071 & \textbf{0.0004} \\
\bottomrule
\end{tabular*}
\caption{Performance of FMR under extended constraint
settings.}
\label{tab:app_extended_constraints}
\end{table}

As reported in Table~\ref{tab:app_extended_constraints},
FMR reduces rRMSE from $0.0071$ to $0.0004$
under the nonlocal constraint.

Together, these results demonstrate the flexibility
of FMR beyond standard initial and boundary conditions.
Different constraints require different compatible
constructions, while the underlying feasible-manifold
learning principle remains unchanged.

\subsection{Optimization Stability of FMR}
\label{app:fmr_optimization_stability}

Although the extension values change during training,
the underlying projection operator remains fixed.
Specifically, the feasible envelope is constructed as
\begin{equation}
q_{\psi}=\mathcal{P}[s_{\psi}],
\qquad
\mathcal{P}=\mathcal{I}-\mathcal{E}\mathcal{C},
\end{equation}
where $\mathcal{P}$ is fixed and satisfies
$\mathcal{C}\mathcal{P}=0$. Consequently,
\begin{equation}
\mathcal{C}[q_{\psi}]=0,
\qquad
\frac{\partial q_{\psi}}{\partial\psi}
=
\mathcal{P}\left[
\frac{\partial s_{\psi}}{\partial\psi}
\right].
\end{equation}

The changing extension values are part of a
differentiable computation graph rather than an
independent optimization process. The feasible
solution set remains unchanged throughout training,
preserving the prescribed traces.

Empirically, FMR converges stably over 1,000 L-BFGS
iterations on Forced Wave without observed envelope
instability.

\subsection{Comparison with Conditional Hard Constraints}
\label{app:conditional_hard_constraints}

Conditional assignments can enforce prescribed values
at specified coordinates but cannot guarantee smooth
compatibility between the interior field and the
prescribed traces. This is particularly important
for wave equations involving second-order derivatives
and initial velocities.

We compare conditional hard constraints (if-Hard)
with FMR on Forced Wave using KAN as the backbone.

\begin{table}[t]
\centering
\small
\begin{tabular*}{\columnwidth}{
@{\extracolsep{\fill}}lcc@{}
}
\toprule
Metric & if-Hard & FMR \\
\midrule
rMAE
& 1.0452 & \textbf{0.0066} \\
rRMSE
& 1.0527 & \textbf{0.0072} \\
Initial jump
& 1.0743 & $\mathbf{1.03\times10^{-4}}$ \\
One-sided velocity
& 1074.31 & \textbf{0.103} \\
\bottomrule
\end{tabular*}
\caption{Comparison between if-Hard and FMR
on Forced Wave using KAN.}
\label{tab:app_conditional_hard_comparison}
\end{table}

As shown in
Table~\ref{tab:app_conditional_hard_comparison},
both methods satisfy the explicitly enforced
constraints to near machine precision.
However, if-Hard exhibits substantially larger
prediction errors and discrepancies near the
initial condition, whereas FMR achieves better
prediction accuracy and smoother boundary behavior.

\section{Extended PDE Benchmarks}
\label{app:extended_pde_benchmarks}

To further evaluate the applicability of SFML beyond
the original benchmark suite, we conduct additional
experiments involving higher wavenumbers, longer time
horizons, nonlinear wave dynamics, and non-unit
aspect-ratio domains.

\subsection{Higher Wavenumbers and Longer Time Horizons}
\label{app:high_frequency_long_time}

We extend the 2D Wave benchmark to a longer time
horizon $T=5$ and a higher wavenumber $K=4$.
As shown in Table~\ref{tab:app_extended_pde_results},
SFML reduces the rMAE of KAN from $0.942366$
to $0.839728$, demonstrating an improvement under
more challenging oscillatory dynamics, although
the remaining prediction error is substantial.

\subsection{Nonlinear Klein--Gordon Equation}
\label{app:klein_gordon}

To investigate the effectiveness of SFML on
nonlinear wave dynamics, we evaluate it on the
nonlinear Klein--Gordon equation using KAN and
PINNMamba as backbones.

SFML reduces the rMAE from $0.131941$ to $0.000016$
for KAN and from $0.057525$ to $0.000618$ for
PINNMamba, demonstrating substantial accuracy
gains for both backbones.

\subsection{Non-Unit Aspect-Ratio Domains}
\label{app:nonunit_domain}

We further evaluate SFML on 2D Wave with a
non-unit aspect-ratio spatial domain:
\begin{equation}
\Omega=[0,2]\times[0,1].
\end{equation}

SFML reduces the rMAE of KAN from $0.343270$
to $0.007581$, supporting its applicability
beyond unit-square spatial domains.

\begin{table}[t]
\centering
\small
\setlength{\tabcolsep}{2.5pt}
\begin{tabular*}{\columnwidth}{
@{\extracolsep{\fill}}llcc@{}
}
\toprule
Setting & Backbone & \shortstack{Base\\rMAE}
& \shortstack{SFML\\rMAE} \\
\midrule
\shortstack[l]{2D Wave\\($T=5$, $K=4$)}
& KAN & 0.942366 & \textbf{0.839728} \\
\addlinespace
Klein--Gordon
& KAN & 0.131941 & \textbf{0.000016} \\
Klein--Gordon
& PINNMamba & 0.057525 & \textbf{0.000618} \\
\addlinespace
\shortstack[l]{2D Wave\\($\Omega=[0,2]\times[0,1]$)}
& KAN & 0.343270 & \textbf{0.007581} \\
\bottomrule
\end{tabular*}
\caption{Performance of SFML on extended PDE benchmarks.}
\label{tab:app_extended_pde_results}
\end{table}

Overall, these results provide further empirical
evidence for the effectiveness of SFML across
diverse wave dynamics, temporal horizons, and
spatial domains.

\section{Grid Density and Evaluation Stability}
\label{app:grid_density}

\subsection{Training-Grid Sensitivity}
\label{app:training_grid_sensitivity}

To investigate the sensitivity of SFML to training-grid
density, we evaluate KAN on 1D Wave using three different
training grids: $51^2$, $101^2$, and $201^2$.
All models are evaluated on a fixed $101^2$ grid.

\begin{table}[t]
\centering
\small
\begin{tabular*}{\columnwidth}{
@{\extracolsep{\fill}}lcc@{}
}
\toprule
Training Grid & Base rRMSE & SFML rRMSE \\
\midrule
$51^2$  & 0.0137 & \textbf{0.0034} \\
$101^2$ & 0.0428 & \textbf{0.0028} \\
$201^2$ & 0.0196 & \textbf{0.0012} \\
\bottomrule
\end{tabular*}
\caption{Training-grid sensitivity on 1D Wave using
KAN. All variants are evaluated on a fixed $101^2$ grid.}
\label{tab:app_training_grid_sensitivity}
\end{table}

As shown in Table~\ref{tab:app_training_grid_sensitivity},
SFML consistently improves prediction accuracy across
all three training-grid densities.

\subsection{Evaluation-Grid Stability}
\label{app:evaluation_grid_stability}

To further investigate whether the reported improvements
depend on the evaluation discretization, we evaluate
models trained on $51^2$ and $201^2$ grids using four
evaluation-grid densities: $101^2$, $201^2$, $401^2$,
and $801^2$.

Across these evaluation grids, all reported errors
vary by less than $0.65\%$, demonstrating evaluation-grid
stability and consistent accuracy gains of SFML across
the tested discretizations.

\end{document}